\documentclass[10pt]{article}
\usepackage[preprint]{tmlr}

\usepackage{amsmath,amsfonts,bm}

\def\eqref#1{equation~\ref{#1}}

\def\1{\bm{1}}

\DeclareMathAlphabet{\mathsfit}{\encodingdefault}{\sfdefault}{m}{sl}
\SetMathAlphabet{\mathsfit}{bold}{\encodingdefault}{\sfdefault}{bx}{n}

\newcommand{\NMODELS}{8}
\newcommand{\NVENDORS}{5}
\newcommand{\NARMS}{13}
\newcommand{\NFACTORIAL}{5}
\newcommand{\BESTMODEL}{gpt-5.5}
\newcommand{\BESTETA}{0.641}
\newcommand{\BESTOPR}{9.9\%}
\newcommand{\WORSTETA}{0.101}
\newcommand{\SMALLMODEL}{Qwen3-8B}

\newcommand{\BENCHNAME}{BaC-77}

\newcommand{\NLANGS}{77}
\newcommand{\NCONFIGS}{78}
\newcommand{\NCELLS}{305}
\newcommand{\NSEEDS}{3}
\newcommand{\NEPSARM}{915}
\newcommand{\RCETA}{0.774}
\newcommand{\RCOPR}{15.5\%}
\newcommand{\RCOPRZERO}{0.2\%}
\newcommand{\OPTETA}{1.000}

\usepackage{hyperref}
\usepackage{url}
\usepackage{booktabs}
\usepackage{graphicx}
\usepackage{algorithm}
\usepackage{algpseudocode}

\title{Multilingual Bulls \& Cows: Large Language Models\\
 Play Worse Than a Simple Algorithmic Policy}

\author{\name Dmitrii Khizbullin \email dmitrii.khizbullin@kaust.edu.sa \\
 \addr King Abdullah University of Science and Technology (KAUST)
 \AND
 \name David R. Pugh \email david.pugh@kaust.edu.sa \\
 \addr King Abdullah University of Science and Technology (KAUST)}

\begin{document}
\maketitle

\begin{abstract}
Interactive benchmarks score whether a model finished a task and ignore the
quality of the decisions that got it there. We introduce a multilingual Bulls \& Cows
environment (\BENCHNAME{})\footnote{\url{https://github.com/dmitrii-khizbullin/bulls_and_cows_77}} in which the two can be separated: the set of legal guesses equals the set of possible answers,
finite and known, so the move with the highest expected information is computable
by enumeration at every turn. Feedback reports only how many letters are correct and how many
misplaced, never which. It is played in \NLANGS{} languages over \NCELLS{}
language--word-length cells, spanning six script types. We score the information a player discards, in bits,
against that greedy one-step optimum, as decision quality $\eta$ and a per-episode
near-optimality rate. Across \NMODELS{} models from \NVENDORS{} vendors, the best
reaches $\eta = \BESTETA{}$ and plays within one bit of that optimum in just \BESTOPR{} of
episodes. No model, at any reasoning setting, has played a single episode
without wasting information. Every one falls below a simple algorithmic policy
that guesses at random among the words consistent with the feedback
($\eta = \RCETA{}$), which also wins on the measures that made the environment
look solved: $95\%$ of episodes in 6.2 turns, against the best model's $87\%$ in
8.8. The models lose by guessing outside the vocabulary and by contradicting
feedback they were given. Among consistent words, they choose better than chance.
\end{abstract}

\section{Introduction}
\label{sec:intro}

When a language model is evaluated on an interactive task, it is almost always
scored on whether it finished~\citep{guertler2025textarena,yao2025spinbenchllmsplanstrategically,turnbench}:
did it solve the puzzle, reach the goal, or produce the right answer? That says
little about how it got there. Two agents can reach the same answer in the same
number of steps while one reasons and the other is lucky, and an outcome score
cannot tell them apart. As models are deployed to act over many turns, this is
the difference we want to measure.

To measure it, we need the best available move at each step. In most interactive
environments the action space is unbounded or cannot be
enumerated~\citep{abdulhai2023lmrlgymbenchmarksmultiturn}, so the best move can
only be approximated, and the approximations are unreliable.
\citet{zhang2026creditgroundtruthauditing} audit LLM-judge scores,
outcome-conditioned log-probability ratios and policy confidence against executed
replay, and find that none identifies causally important steps better than chance.

We instead use an environment where the best move can be computed. Bulls \& Cows
is an old word-guessing game. Our environment draws a secret word, the player
guesses a word of the same length, and the reply is two numbers: how many letters
are correct and in the right position (\emph{bulls}), and how many occur in the
secret but elsewhere (\emph{cows}). The reply never says \emph{which} letters, so
it is consistent with many secrets, and the player must choose guesses that divide
the remaining possibilities well. Playing it well takes three things at once:
knowing many words of the right length, finding one consistent with every reply so
far, and, when several fit, choosing the one that reveals the most. One game, from the first guess to the secret or
the end of the budget, is an \emph{episode}. The key property is that every legal
guess is a possible answer, drawn from a finite, known list. The expected
information of every available move can therefore be computed by enumeration at
every turn, and the information a player gives away can be counted exactly, in
bits.

We build the game in \NLANGS{} languages. Besides coverage, this matters because
what counts as a letter depends on the writing system. Korean, for example, can
be treated as an alphabet of 51 jamo or as an inventory of 11{,}172 syllable
blocks, so the scoring function itself changes from language to language. In our
results, the language affects decision quality more than the choice of model does.

By the usual metrics, current models play this game well: \BESTMODEL{} finds the
secret in $87.3\%$ of episodes. Measured against the best move available at each
turn, the picture changes. It played within one bit of the best available line in
only \BESTOPR{} of episodes, and it did not finish a single one of its \NEPSARM{}
episodes without discarding information it could have kept.
We also compare with a simple algorithmic policy, which we call
\emph{random-consistent}. It is given the answer set,
keeps the words consistent with every reply so far, and guesses one of them
uniformly at random. It solves more episodes than \BESTMODEL{} ($94.5\%$ against
$87.3\%$), takes fewer turns to do it ($6.24$ against $8.84$), and wastes less
information along the way (decision quality \RCETA{} against \BESTETA{}). No model
we tested, at either reasoning setting, closes that gap. Among guesses consistent
with the feedback, every model chooses better than this policy does. The gap comes
from guesses outside the vocabulary and from guesses that contradict earlier
feedback (Section~\ref{sec:spine}).

The same episodes give two further results. First, decision quality ranges from
$0.852$ to $0.135$ across languages for a single model, wider than the range from
the best model to the worst. Second, four kinds of failure vary independently of
each other: knowing the words, obeying the rules, handling the script, and
reasoning about the feedback. A solve rate merges all four into one number.

\subsection{Contributions}
\label{sec:contributions}

\begin{enumerate}
\item \textbf{A measure of decision quality against a computable
ceiling.} We score the information a player discards, in bits, against a per-turn
optimum obtained by enumerating the full legal action set, and aggregate it over
an episode into a near-optimality rate. Each ingredient has precedents. What is
new is the combination, and Section~\ref{sec:related} shows how each related
measure differs from ours.

\item \textbf{An environment in which that measure is available.} We are not aware
of a published LLM benchmark that plays a word-based code-breaking game with
aggregate positional-count feedback (bulls and cows report how many letters are
correct, never which), and none does so multilingually.
Section~\ref{sec:related} lists the closest prior work we found.
\end{enumerate}

All other results confirm or extend existing work and are labelled as such. We
release the environment as \BENCHNAME{}, usable as a benchmark and as a
reinforcement-learning environment.

\section{Related work}
\label{sec:related}

\subsection{Deduction games in LLM evaluation}

Word and code-breaking games are established evaluation tools. Wordle-style
and Mastermind-style environments ship in
clembench~\citep{chalamalasetti2023clembenchusinggameplay,beyer2024clembench2024challengingdynamiccomplementary},
LMRL-Gym~\citep{abdulhai2023lmrlgymbenchmarksmultiturn},
TextArena~\citep{guertler2025textarena},
MastermindEval~\citep{golde2025mastermindevalsimplescalablereasoning},
Reasoning Gym~\citep{stojanovski2025reasoninggymreasoningenvironments} and
DeepMind's Multi-Turn Puzzles~\citep{badola2025multiturnpuzzlesevaluatinginteractive}.
All of them return a label for each letter or position. Ours returns only two
counts.

Jotto returns
counts of common letters without positions and has been studied
formally~\citep{Beeler1971InformationTA,ganzfried2016computingstronggametheoreticstrategies},
but has not been used as an LLM benchmark. TextArena's Mastermind variant is
Bulls \& Cows played with \emph{digits}. Neither is multilingual, and both are
closest to our second contribution.

The closest benchmark overall is TurnBench-MS~\citep{turnbench}: an interactive
code-breaking task with hidden rules, sequential guesses and structured feedback,
scored by accuracy and average turns. It covers the same kind of task but does
not report how much information a move discarded (Section~\ref{sec:whynot}).

\subsection{Related measures}
\label{sec:n1-neighbours}

Three lines of work report something close to our measure, and each differs from
it in one respect.
\citet{ozelim2026measuringincontextalgorithmicreasoning} report regret in bits
against an enumerated Bayes-optimal reference, but over a passive predictive
distribution. There is no agent, no action set and no episode, so the regret
belongs to a prediction, not to a decision.
\citet{ta2026turnregretregretbasedmultiturn} report per-episode regret in an LLM
benchmark, but against a reference policy that their own limitations describe as
benchmark-relative, not an oracle, so it is not an optimum.
The cognitive-science line measures per-action information gain against an exact
optimum over an enumerable
set~\citep{Ruggeri_2016,Meder_2019,Nelson_2014}, but as a mean per question that
is never summed over an episode or treated as regret.
\citet{grand2024looselipssinkships,grand2025shootfirstaskquestions}
take the best of the model's own sampled candidates instead of the best over the
full legal action set.

The closest result to ours is \citet{bertolazzi-etal-2023-chatgpts}, who found
ChatGPT's expected information gain in twenty questions far from optimal and below
their own baseline. Section~\ref{sec:spine} reports what this looks like for
current models, across writing systems, against a simple algorithmic policy.

\subsection{Multilingual scope}

General-purpose multilingual benchmarks reach further than any deductive
environment: Global PIQA~\citep{chang2025globalpiqaevaluatingcommonsense} spans
141 language varieties and Belebele~\citep{belebele} 122 language variants. Among
multilingual \emph{deductive-game} benchmarks the previous maximum is 14
languages, in the Multilingual Reasoning
Gym~\citep{dobler2026multilingualreasoninggymmultilingual}, while \BENCHNAME{}
covers \NLANGS{}. What matters most for us is coverage of script \emph{types}
(alphabets, abjads, abugidas, featural, moraic and logographic systems), because
the scoring function changes with the script.

\section{The environment}
\label{sec:env}

Our environment draws a secret word of $n$ letters from an \emph{answer set} $A$
and returns, for each guess, the count of \emph{bulls} and \emph{cows} defined in
Section~\ref{sec:intro}. Every word, secret or guess, has all its letters
distinct, which removes the repeated-symbol accounting that complicates scoring in
Mastermind variants and makes a repeated letter an illegal action. A
(language configuration, word length) pair is a \emph{cell}, of which the
benchmark holds \NCELLS{}. An \emph{episode} is one game on one cell, played
until the player names the secret or exhausts its budget of actions.

We scale the action budget as $2\lceil \log_2 |A| \rceil$ and set it high. That
spends compute and cannot help a weak player, since our metric charges bits and
not turns. The number of possible replies is small: at word length $n$ our
environment returns
$\tfrac{(n+1)(n+2)}{2} - 1$ distinct replies, five at $n=2$, so a short word over
a large alphabet cannot be narrowed quickly even with optimal play
(Section~\ref{sec:limitations}).

We set the guess set equal to the answer set, $A = G$, for two reasons. First,
both sets are then finite, known and identical, so the expected information of
every legal action can be evaluated by enumeration at every turn: the per-turn optimum is computed by enumeration, as the measurement in
Section~\ref{sec:metrics} requires. Second, the resulting environment (a
word-based code-breaking game with aggregate positional-count feedback, played
across many languages) is, as far as we know, not covered in the literature
(Section~\ref{sec:related}).

\begin{figure}[t]
\begin{center}
\includegraphics[width=0.612\linewidth]{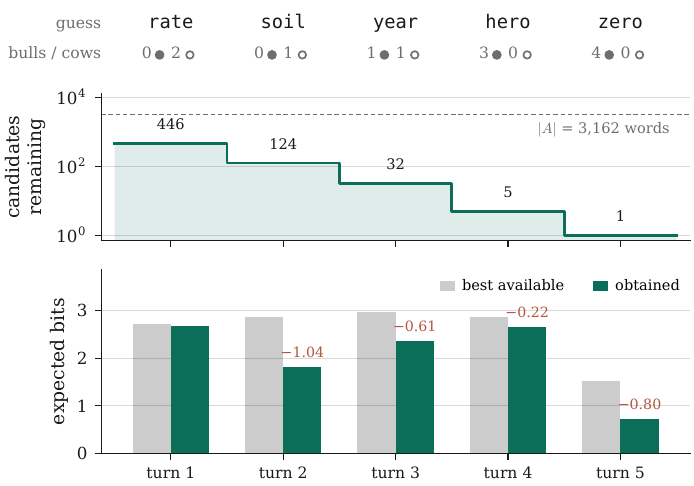}
\end{center}
\caption{\textbf{One episode, end to end.} gpt-5.5 on a four-letter English secret drawn
from $3{,}162$ candidates: guess and feedback (top), the candidate set collapsing
(middle), bits available against bits taken (bottom). Total regret 2.71 bits,
$\eta = 10.23/12.94 = 0.790$.}
\label{fig:episode}
\end{figure}

Figure~\ref{fig:episode} follows one episode through the guesses, the candidate
set and the metric. It was chosen by a fixed rule, among gpt-5.5's solved
Latin-script episodes of five to eight turns, the one whose regret is closest to
that model's median, so it is typical by construction. Turn~2 shows the
characteristic shape: after \texttt{soil} returned a single cow, 2.86 bits were
available and the model took 1.82. Most of the lost information comes from many
decisions of this size, not from a few blunders.

\subsection{Orthography as data}

We give each language an explicit orthography, its alphabet, its digraphs, a
normalisation and case-folding rule, and whether letters are counted by codepoint
or by extended grapheme cluster. Unicode codepoints are not the right unit.
Hungarian \texttt{agy} is two letters, \texttt{a} followed by the digraph
\texttt{gy}. Counting codepoints returns three, and a guess built on that count
is rejected as malformed. Abugidas need the opposite treatment: an akshara inventory
runs to thousands and cannot be enumerated, so those languages are segmented by
grapheme cluster and validated against a script range. Our benchmark spans six
script \emph{types} (alphabets, abjads, abugidas, featural, moraic and
logographic), and the scoring rule is defined per language.

\subsection{The unit control}

The writing system does not fully determine what counts as a letter, so we
include one language under two definitions. Korean appears as \texttt{ko\_jamo}, whose
alphabet is the 51 jamo, and as \texttt{ko\_syllable}, whose alphabet is the
11{,}172 precomposed syllable blocks. The words, corpus, task and feedback are
identical across the pair, and the two overlap at $n = 3$ and $n = 4$. Chinese uses a larger unit in \texttt{zh\_char}, where the unit is the Han
character
and $|A| = 17{,}849$ at $n = 2$.

Sub-character treatment of Hangul is established work:
EXECUTE~\citep{edman2025executemultilingualbenchmarkllm} probes jamo-level
understanding, TASE~\citep{zhao2026tasetokenawarenessstructured} decomposes Korean
explicitly, and \citet{kim2026scriptsubcharactercompositionalrepresentation}
report that 92.75\% of Korean morphological modification is sub-character. What we
add is narrower: we vary the unit of the task while holding the word list, the
corpus, the task and the scoring rule fixed, so a model that miscounts the unit is
penalised inside the episode.

Korean's two entries are why \NLANGS{} languages give \NCONFIGS{}
configurations. Our statistical unit is the configuration.

\subsection{Answer sets and contamination resistance}

For a language and a length $n$, the answer set is the most frequent noun lemmas
at that length whose letters are all distinct. Frequency acts as a threshold:
every lemma above it is admitted, so $|A|$ and the information an episode
contains, $\log_2|A|$, follow from the language and its lexicon. Cells stay
comparable across languages whose answer sets differ by two orders of magnitude.
Appendix~\ref{app:corpus} gives the extraction.

\begin{algorithm}[t]
\caption{Answer-set construction for one cell. $\mathcal{L}$ is a lexicon of
canonical forms with part-of-speech tags, $f$ a frequency estimate, $O$ the
language's orthography, and $\kappa$ a per-language cap on candidates.}
\label{alg:answerset}
\begin{algorithmic}[1]
\Require language $\ell$ with orthography $O$; word length $n$; lexicon
 $\mathcal{L}$; frequency $f\colon \mathcal{L} \to \mathbb{R} \cup \{\bot\}$;
 admissible parts of speech $P$; cap $\kappa_\ell$
\Ensure answer set $A$
\State $\mathcal{L} \gets \{\, w \in \mathcal{L} : f(w) \neq \bot \,\}$
 \Comment{unrankable is unguessable}
\State $C \gets \emptyset$ \Comment{a map keyed by letter tuple}
\ForAll{$w \in \mathcal{L}$}
 \State $t \gets \textsc{Segment}(w, O)$
 \Comment{letters under $O$, never Unicode codepoints}
 \If{$|t| \neq n$ \textbf{or} $t$ repeats a letter} \State \textbf{continue} \EndIf
 \If{$t \notin C$ \textbf{or} $f(w) > f(C[t])$} \State $C[t] \gets w$
 \Comment{keep the more frequent of two indistinguishable words}
 \EndIf
\EndFor
\State $A \gets \textsc{Sort}\bigl(C,\ \text{by } {-}f(w) \text{ then } w\bigr)$
 \Comment{total order, no ties}
\State $A \gets A[1 \mathbin{:} \kappa_\ell]$ \Comment{cap \emph{before} filtering}
\State $A \gets \langle\, w \in A : \mathrm{pos}(w) \in P \,\rangle$
\State \Return $A$
\end{algorithmic}
\end{algorithm}

Algorithm~\ref{alg:answerset} states the construction. Discarding forms with no
frequency estimate (line 1) keeps an episode from testing obscure-vocabulary
recall, and capping before the part-of-speech filter (lines 13--14) keeps the
filtered set inside the unfiltered one.

One step matters for the metric. Words sharing a letter tuple are
collapsed to the most frequent (lines 8--9), because two words with the same
letters in the same positions produce identical feedback against every guess and
are \emph{indistinguishable to the environment}. Keeping both would put
probability mass on a distinction no guess could resolve, and the per-turn
optimum over that set would be wrong. It is also why $|A|$ is smaller
than a raw count of $n$-letter lemmas.

We draw secrets per episode instead of fixing them in advance, so no instance
list exists to leak, and the \NCELLS{} cells admit $259{,}497$ distinct secrets,
enough for an evaluation to draw episodes no earlier one used. This does not
make the benchmark immune to contamination.
LiveBench~\citep{white2025livebenchchallengingcontaminationlimitedllm} calls
itself contamination-\emph{limited}, and
\citet{xie2025memorizationlargelanguagemodels} show procedurally generated
puzzles are memorised nonetheless. The resistance we claim comes from the size
of the instance space: a model may have seen words from $A$, but not the specific
episodes it is asked to play.

\subsection{The released training and validation split}
\label{sec:splits}

\BENCHNAME{} ships with an official split for reinforcement-learning use.
Even seeds are the training half, odd seeds the held-out validation
half, giving three views of one environment: the full mix for evaluation, and
the two halves for training and validation.

Splitting on seed instead of on cell, language or word length makes the two
halves equivalent. Every configuration, every length and every difficulty
appears in both, so the held-out half has the same distribution as the full mix.
Every number in this paper is on the full mix, and we train on no part of it.

\section{Measuring decision quality}
\label{sec:metrics}

\subsection{Scoring decisions instead of outcomes}
\label{sec:decision-not-outcome}

A player who guesses well can still be unlucky. A guess that partitions the live
candidate set into ten equally likely classes is worth $\log_2 10$ bits whichever
class the feedback names, so scoring what a guess \emph{realised} instead of what
it was \emph{worth} charges luck to the policy. Outcome scoring also moves the
ceiling: under it the greedy optimal player scores $\eta = 0.903$, not
$1$, and the ceiling then drifts with the instance mix instead of being a property
of the metric. We therefore score the decision, taking numerator and denominator
as expectations over the same candidate set before the feedback is revealed.

This gives a simple check. If every guess is the best available, the two sums
are identical and $\eta$ is exactly $1$. The greedy optimal policy over all
\NEPSARM{} episodes of the \emph{frozen mix}, the fixed set of cells, seeds and
secrets that every model plays (Section~\ref{sec:protocol}), returns
$\eta = \OPTETA{}$ and OPR@0 $= 100\%$.

\subsection{$\eta$: decision quality}
\label{sec:eta}

Write $C_t$ for the set of words still consistent with the feedback received
before turn $t$, and $\mathbb{E}[\mathrm{bits}(g)]$ for the Shannon entropy of
the partition that guess $g$ induces on $C_t$. Decision quality is the ratio of
information taken to information available:
\begin{equation}
\eta \;=\; \frac{\sum_t \mathbb{E}[\mathrm{bits}(g_t)]}
 {\sum_t \max_{g \in G} \mathbb{E}[\mathrm{bits}(g)]}
\label{eq:eta}
\end{equation}
where $g_t$ is the guess actually played. The per-turn shortfall $\max_{g}
\mathbb{E}[\mathrm{bits}(g)] - \mathbb{E}[\mathrm{bits}(g_t)]$ is that turn's
\emph{decision regret}, and its sum over an episode is the episode's total decision regret, the denominator of $\eta$ minus its numerator, in bits.
Because $A = G$, the maximum is taken by enumeration over the entire legal action
set. A guess
the environment rejects contributes $0$ to the numerator and the full available
value to the denominator, so an illegal action is charged the full
information it wasted, and no separate penalty term is needed. Then $\eta \in [0,1]$,
and $\eta = 1$ if and only if every decision maximised expected information.

Our denominator is the greedy one-step expected-information optimum instead of the
dynamic-programming policy that minimises expected turns over an episode and is a
harder object~\citep{bertsimas}. We call it the \emph{greedy optimum}
throughout. Distance from this optimum is not the same as distance from perfect
play. $\eta$ rewards probing: a word that cannot be the answer but splits the
candidate set well scores high, while counting turns would penalise it.
Setting $A = G$ limits probes to real words but allows inconsistent ones,
and allowing any string of distinct letters raises the best first-move
information by only $0$ to $4\%$ in seven cells we checked exhaustively.
$\eta$ is deliberately a joint measure: counting letters, knowing which words are
common and deducing from feedback all enter it, as when a person plays.
Section~\ref{sec:spine} separates them.

\subsection{OPR@$\varepsilon$: an episode-level near-optimality rate}
\label{sec:opr}

$\eta$ averages over decisions and so cannot say whether any single episode was
played well: an \emph{arm} (one model at one reasoning setting) at $\eta = 0.641$
may have played every episode moderately or
a few of them perfectly. We therefore also report the \emph{near-optimal play rate}, OPR@$\varepsilon$:
the share of episodes in which the player gave away no more than a fixed budget
of information in total:
\begin{equation}
\mathrm{OPR}@\varepsilon \;=\;
\frac{\bigl|\{\text{episodes with total decision regret} \le \varepsilon\}\bigr|}
 {|\text{episodes}|}
\label{eq:opr}
\end{equation}

For the rate to stay informative as models improve, it should be low but above
zero for today's best models, near zero for weaker ones, and computable at the
ceiling. Table~\ref{tab:epsilon} in
Appendix~\ref{app:metric} reports each candidate. At $\varepsilon = 0$ every arm
scores $0.0\%$, which does not distinguish a hard task from a broken one. At
$\varepsilon = 2$ the best model reaches $36.5\%$, leaving little room for
improvement to register. We set $\varepsilon = 1$ bit, one binary distinction, the smallest unit the measure uses. OPR@0 is reported beside it, as ImageNet reported top-5 beside
top-1, and retains resolution when OPR@1bit saturates.

We freeze $\varepsilon$, the cell mix and the seed count from first publication,
since a threshold re-chosen after seeing the numbers is not comparable across
years. The two measures differ in one respect. OPR depends on how much
information a cell contains, so it is only comparable over one fixed mix, while
$\eta$ is normalised per turn and does not ($r = +0.03$ with $\log_2|A|$ across
all \NCELLS{} cells).
Rankings in this paper use decision quality $\eta$.

\subsection{Statistical inference}
\label{sec:stats}
\label{sec:whynot}
\label{sec:no-opr-ranking}

Our statistics rest on three choices. First, we cluster on language. Episodes in
the same language share a dictionary and an orthography, and treating all
\NEPSARM{} episodes of an arm as independent would narrow every interval by
roughly the square root of the cells per language~\citep{miller2024}.
\citet{miller2024} cluster MGSM by item, across languages. We cluster by language
because that is where our sampling happened, and the sampling design is what
decides the clustering unit~\citep{abadie2023}. Second, we pair on cells: every arm meets the same
secrets, so comparisons are paired per episode, which removes cell difficulty,
the dominant variance component, and is the estimator given as Eq.~8 of
\citet{miller2024}. Third, we use permutation $p$-values: $\eta$ is a ratio of
sums and per-episode regret is bounded and zero-inflated, and permutation is
conservative on corpus-level ratio metrics where the bootstrap is
anti-conservative~\citep{riezler2005}. We permute $10^4$ times and write
$p < 0.001$ instead of a point value fixed by the replicate count. Intervals come
from a clustered bootstrap. Appendix~\ref{app:metric} gives the estimator in full.

We report contrasts between adjacent arms as
paired differences with intervals instead of positions in an ordering, since
marginal intervals carry cell difficulty that cancels under pairing: gpt-5.5 and
gpt-5.6-terra have marginal $\eta$ intervals that overlap across most of their
range, while paired on all \NEPSARM{} shared episodes the difference is $+0.051$,
95\% CI $[+0.037, +0.066]$, $p < 0.001$. And where a contrast is unresolved we
report it as such: gpt-5.6-terra against gpt-5.6-luna gives $+0.011$, 95\% CI
$[-0.000, +0.023]$, $p = 0.064$, and we make no claim about their order. No result
in this paper rests on a comparison that close.

\section{Experimental protocol}
\label{sec:protocol}

\textbf{The frozen mix.} All our results come from one fixed set of instances: the
\NCONFIGS{} playable configurations (\NLANGS{} languages, Korean entering twice
under the two unit definitions of Section~\ref{sec:env}) crossed with word
lengths two to eight wherever a language has an answer set at that length, giving
\NCELLS{} cells, each played at \NSEEDS{} seeds for \NEPSARM{} episodes per
complete arm. The seeds fix the secrets, so \emph{every arm meets the same secrets
in the same cells}, which makes the paired analysis of Section~\ref{sec:stats}
possible. We fixed the mix, the seed count and $\varepsilon$ before our first
reported run and have not changed since.

\textbf{Arms.} An \emph{arm} is one model at one reasoning setting run over our
whole mix, and each arm is one row in our tables. We report \NARMS{}:
\NMODELS{} models from \NVENDORS{} vendors with reasoning enabled, and the
\NFACTORIAL{} that also permit it to be disabled, run again with it off on the
same cells and secrets. Arms are never compared across models at different
settings, since a comparison drawn at unmatched inference budgets measures the
budget instead of the models~\citep{mcfadyen2026inferencecomputeshapesfrontier}.
Appendix~\ref{app:reasoning} reports that control. Three models offer only one
setting and are reported at it, so matched budgets are not always possible.

We include arms run at fewer seeds. Two arms were run at one seed instead of
\NSEEDS{}. A seed is a replicate, so fewer seeds widen an interval without biasing
the estimate, and excluding those arms would drop two vendors with no gain in
validity. What must match is the set of cells, and it does.

\textbf{Reference policies.} Two reference policies, which we call
\emph{anchors}, play the same cells, seeds and secrets as every arm and are scored
by the same code. \emph{Random-consistent} is given the answer set, keeps the
words consistent with every reply so far, and guesses one of them uniformly at
random. \emph{Entropy-optimal} plays the greedy optimum at every turn and so scores
$\eta = 1$ by construction. Appendix~\ref{app:anchors} describes both.

\textbf{Interaction.} Each turn is an independent request. The model receives
the system prompt and a single user message re-rendering its own guesses and the
feedback so far, and we carry no assistant turn forward, so its earlier
reasoning is not visible to it. We chose this because reasoning traces run to
thousands of tokens per turn, and carrying them forward would push long episodes
past the models' context limits. The game information itself, every guess and its
reply, is in every prompt, so the state a decision is made from is fully observable
and identical in form at every turn.

\textbf{Coverage.} Every reported arm attempted every cell. We exclude episodes
that failed to complete, never retry or impute them, and report each arm's
surviving share as a coverage column. Because those failures correlate with cell
difficulty, the exclusion is not neutral (Section~\ref{sec:limitations}).
Per-arm seed and episode counts are in Appendix~\ref{app:coverage}.
Everything needed to reproduce the runs is in Appendix~\ref{app:harness}, with the
prompts in Appendix~\ref{app:prompts}.

\section{Results}
\label{sec:results}

\subsection{How far models are from the greedy optimum}
\label{sec:spine}

Table~\ref{tab:ladder} lists both reference policies and every reasoning-on arm. \textbf{Every model scores below random-consistent}: the best,
\BESTMODEL{}~\citep{singh2026openaigpt5card}, reaches $\eta = \BESTETA{}$ against the policy's \RCETA{}, and the
weakest \WORSTETA{}. Paired on identical cells and secrets and clustered on
language, the margin runs from $-0.133$ for \BESTMODEL{} (95\% CI
$[-0.165, -0.103]$) to $-0.315$ for tencent/hy3, every interval excluding zero at
$p < 0.001$.

OPR@0 shows the same more directly. Random-consistent scores OPR@0 $= \RCOPRZERO{}$,
two of \NEPSARM{} episodes played without discarding any information, and no model
exceeds $0.0\%$ in any of the \NARMS{} arms we ran.

Win rate and mean turns, the metrics under which the environment looks nearly
solved, order the players the same way: random-consistent solves $94.5\%$ of episodes in 6.24 turns
against \BESTMODEL{}'s $87.3\%$ in 8.84.

On guesses that are legal and consistent with all feedback, every arm beats
random-consistent at the same state (\BESTMODEL{}: $0.81$ against $0.77$). The gap
comes from rejected guesses and from guesses that contradict earlier feedback
(Appendix~\ref{app:anchors}). The rejected guesses measure lexical access as much
as reasoning: the prompt states the rule that defines the answer set, not its words.

\begin{figure}[t]
\begin{center}
\includegraphics[width=0.94\linewidth]{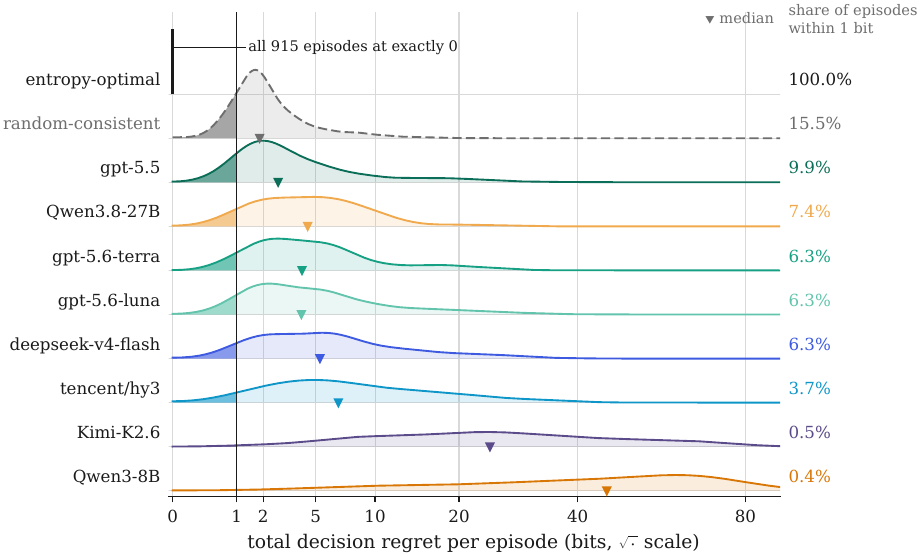}
\end{center}
\caption{\textbf{Total decision regret per episode}, in bits, on a $\sqrt{\cdot}$ scale.
Entropy-optimal is a stem at zero, and every model's mass lies right of
random-consistent. Shading marks the OPR@1bit region, triangles the medians, and
rows are ordered by OPR@1bit. Section~\ref{sec:spine} reads the tails.}
\label{fig:regret}
\end{figure}

\begin{figure}[t]
\begin{center}
\includegraphics[width=1.0\linewidth]{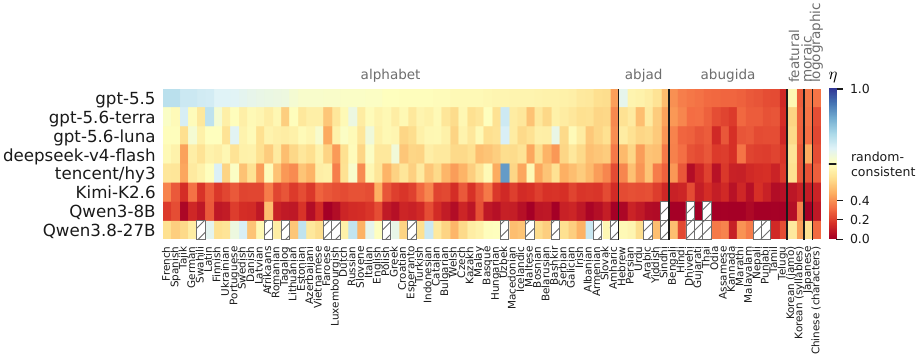}
\end{center}
\caption{\textbf{Decision quality $\eta$ by model and configuration.} The scale diverges
at random-consistent ($\eta = \RCETA{}$), so warm cells are below the anchor and
cool above. Columns are grouped by script family, then by \BESTMODEL{}'s $\eta$.
Hatched cells hold no scored episode.}
\label{fig:heatmap}
\end{figure}

Figure~\ref{fig:regret} shows why a threshold understates the gap.
\BESTMODEL{}'s median episode wastes 2.72 bits against the anchor's 1.85, and at
the ninetieth percentile the two are 11.55 and 5.27. Models play close to the anchor
on their good episodes and far worse on their bad ones, which a left-tail
threshold cannot see. Figure~\ref{fig:heatmap} gives the result cell by cell
instead of pooled: 46 of 543 model $\times$ configuration cells reach the
anchor's decision quality, so the result does not come from pooling different
configurations.

\begin{table}[t]
\caption{\textbf{Decision quality by arm} on the frozen mix, ranked by $\eta$. Coverage is the share of the
\NEPSARM{} episodes of a complete arm that were scored. The two Qwen arms completed
slightly easier episodes than average, and their $\eta$ stays below
random-consistent after correcting for this.}
\label{tab:ladder}
\begin{center}
\small
\begin{tabular}{llrrrr}
\toprule
player & vendor & OPR@1bit & OPR@0 & $\eta$ & cov. \\
\midrule
    entropy-optimal & --- & 100\% & 100\% & \OPTETA{} & --- \\
    random-consistent & --- & \RCOPR{} & \RCOPRZERO{} & \RCETA{} & --- \\
\midrule
    gpt-5.5 & OpenAI & \textbf{9.9\%} & 0.0\% & \textbf{0.641} & 100\% \\
    gpt-5.6-terra & OpenAI & 6.3\% & 0.0\% & 0.590 & 100\% \\
    Qwen3.8-27B & Alibaba & 7.4\% & 0.0\% & 0.589 & 35\% \\
    gpt-5.6-luna & OpenAI & 6.3\% & 0.0\% & 0.578 & 100\% \\
    deepseek-v4-flash & DeepSeek & 6.3\% & 0.0\% & 0.538 & 93\% \\
    tencent/hy3-preview & Tencent & 3.7\% & 0.0\% & 0.462 & 98\% \\
    Kimi-K2.6 & Moonshot & 0.5\% & 0.0\% & 0.200 & 96\% \\
    \SMALLMODEL{} & Alibaba & 0.4\% & 0.0\% & \WORSTETA{} & 89\% \\
\bottomrule
\end{tabular}
\end{center}
\end{table}

\subsection{How models rank at their best, and the effect of scale}
\label{sec:ranking}

\begin{figure}[t]
\begin{center}
\includegraphics[width=0.51\linewidth]{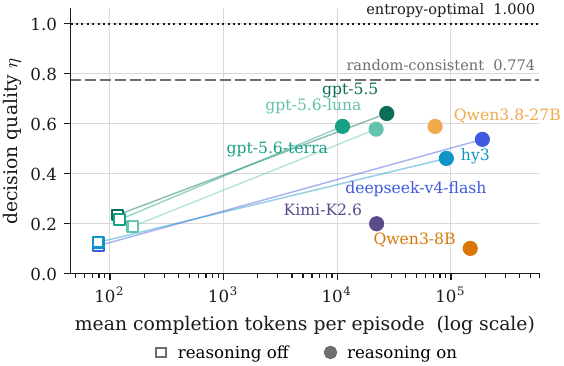}
\end{center}
\caption{\textbf{Mean completion tokens per episode against decision quality
$\eta$}, one point per arm,
lines joining the two arms of one model. The axis is \emph{total} completion
tokens, since three deployments report zero reasoning tokens on every turn.}
\label{fig:tokens}
\end{figure}

Across the reasoning-on arms, decision quality ranges from \WORSTETA{} to
\BESTETA{}.
Figure~\ref{fig:tokens} plots each arm's mean completion tokens per episode
against its $\eta$. Within a model the return on generated tokens is steep
and consistent: enabling reasoning multiplies tokens by roughly $150\times$ and raises $\eta$ by
$+0.34$ to $+0.43$. Across vendors, however, it is flat or inverted.
gpt-5.6-terra reaches $92\%$ of \BESTMODEL{}'s $\eta$ on $41\%$ of its tokens,
while \SMALLMODEL{} spends about 148k tokens per episode to reach \WORSTETA{}.
Token count therefore predicts decision quality only among one model's own arms.

Model size helps within a family but not across families. Two Qwen arms differ by
$3.4\times$ in parameters and by almost the whole range of the table:
\SMALLMODEL{}~\citep{yang2025qwen3technicalreport} reaches \WORSTETA{} on about
148k completion tokens per episode, Qwen3.8-27B $0.589$ on 73k, half the tokens
for six times the decision quality. Across families, size does not help:
\SMALLMODEL{} sits below all five reasoning-\emph{off} arms of other vendors.

\begin{figure}[t]
\begin{center}
\includegraphics[width=0.782\linewidth]{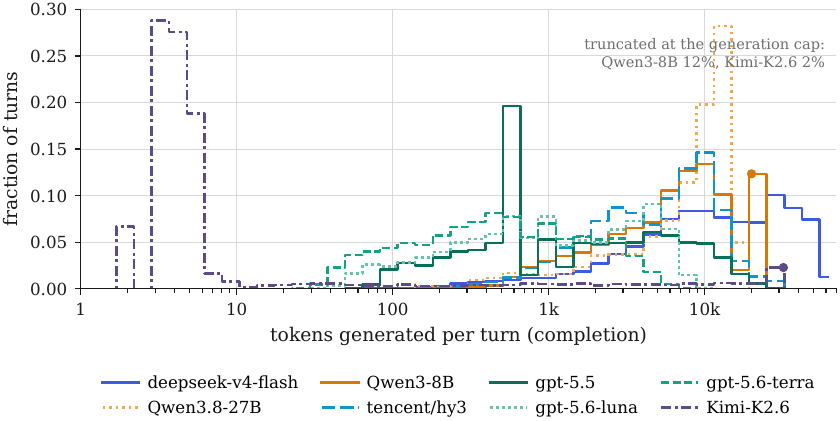}
\end{center}
\caption{\textbf{Per-turn generation length}, log $x$, every reasoning-on arm. Total
completion tokens, since three deployments do not itemise reasoning, for the reason given in
Section~\ref{sec:ranking}. The three regimes and Kimi-K2.6's bimodality are
discussed there.}
\label{fig:thinking}
\end{figure}

Figure~\ref{fig:thinking} shows what those tokens contain: the arms use them in
different ways. Some vendors report reasoning tokens and emit them steadily. In others, however, deliberation is invisible but counted, and a single DeepSeek~\citep{deepseekai2026deepseekv4highlyefficientmilliontoken}
turn can consume $63{,}588$ tokens to return six characters of text. Others put
their deliberation in the response. Kimi-K2.6~\citep{kimiteam2026kimik2openagentic} is sharply bimodal, with a per-turn
median of four completion tokens and a ninety-ninth percentile at the
generation cap.

\subsection{Which capability failed}
\label{sec:decomposition}

A solve rate says that an episode was lost, not why. To see why, we sort every
action into one of four bins. A \emph{scored} action is legal and in
the answer set, and is the only kind that can gain information. An
\emph{out-of-vocabulary} action is well formed for the orthography but is not a
word in $A$, and measures lexical access. A \emph{repeated} action violates the
distinct-letter rule, and measures constraint following. A \emph{malformed} action
has the wrong length under the language's own segmentation, and measures grapheme
handling. The remaining regret on scored actions measures deduction.

Table~\ref{tab:bins} decomposes every arm this way, and the four bins move
independently. tencent/hy3~\citep{tencent2026hy3} reaches only $48.5\%$ scored actions on $36.7\%$
out-of-vocabulary, more than twice \BESTMODEL{}'s rate, while its repeated-letter
rate stays within two points of it: the model follows the rules and does not know
the words. Disabling reasoning moves repeated letters from $0.4$--$2.3\%$ to
$9.6$--$14.9\%$ and malformed actions from $2.8$--$12.5\%$ to $20.5$--$27.1\%$,
while out-of-vocabulary barely shifts ($16.1\%$ to $23.3\%$ for \BESTMODEL{}). A solve rate merges all four and can report the same number for a model that
cannot deduce and one that cannot spell.

\begin{table}[t]
\caption{\textbf{Failure decomposition.} Every action falls into one bin, so the
last four columns sum to $100\%$, and only \emph{scored} actions can earn
information. A dash marks the two models that expose no usable reasoning control.
Figure~\ref{fig:bins} plots the same decomposition.}
\label{tab:bins}
\begin{center}
\small
\begin{tabular}{llrrrrrr}
\toprule
 & & & mean & \multicolumn{4}{c}{share of all actions} \\
\cmidrule(l){5-8}
arm & thinking & solved & turns & scored & OOV & repeated & malformed \\
\midrule
gpt-5.5 & \texttt{medium} & 87.3\% & 8.84 & 80.4\% & 16.1\% & 0.7\% & 2.8\% \\
gpt-5.6-terra & \texttt{medium} & 79.2\% & 12.02 & 79.6\% & 16.1\% & 1.0\% & 3.4\% \\
gpt-5.6-luna & \texttt{medium} & 75.0\% & 11.94 & 72.5\% & 22.0\% & 0.4\% & 5.1\% \\
deepseek-v4-flash & \texttt{medium} & 70.5\% & 11.33 & 53.7\% & 41.7\% & 0.4\% & 4.2\% \\
tencent/hy3 & \texttt{medium} & 52.3\% & 14.33 & 48.5\% & 36.7\% & 2.3\% & 12.5\% \\
Kimi-K2.6 & --- & 22.5\% & 18.07 & 35.3\% & 23.3\% & 12.7\% & 28.6\% \\
Qwen3-8B & --- & 10.3\% & 18.44 & 20.6\% & 45.1\% & 5.3\% & 29.0\% \\
Qwen3.8-27B & \texttt{medium} & 86.1\% & 8.60 & 80.1\% & 16.9\% & 0.2\% & 2.8\% \\
\midrule
gpt-5.5 & \texttt{none} & 12.2\% & 18.53 & 41.7\% & 23.3\% & 14.2\% & 20.8\% \\
gpt-5.6-terra & \texttt{none} & 4.4\% & 19.04 & 49.2\% & 17.7\% & 12.7\% & 20.5\% \\
gpt-5.6-luna & \texttt{none} & 3.8\% & 19.17 & 40.9\% & 18.9\% & 14.1\% & 26.1\% \\
deepseek-v4-flash & \texttt{none} & 1.9\% & 19.29 & 32.4\% & 31.5\% & 9.6\% & 26.6\% \\
tencent/hy3 & \texttt{none} & 2.0\% & 19.22 & 30.5\% & 27.5\% & 14.9\% & 27.1\% \\
\bottomrule
\end{tabular}
\end{center}
\end{table}

\subsection{How much the writing system matters}
\label{sec:secondary}
\label{sec:orthography}

Decision quality varies more across languages than across models. For
\BESTMODEL{} it runs from $0.852$ on French to $0.135$ on Telugu, and \textbf{51
of the \NCONFIGS{} configurations fall below random-consistent}, a spread wider
than the distance between the best and worst model in Table~\ref{tab:ladder}.

\begin{figure}[t]
\begin{center}
\includegraphics[width=0.66\linewidth]{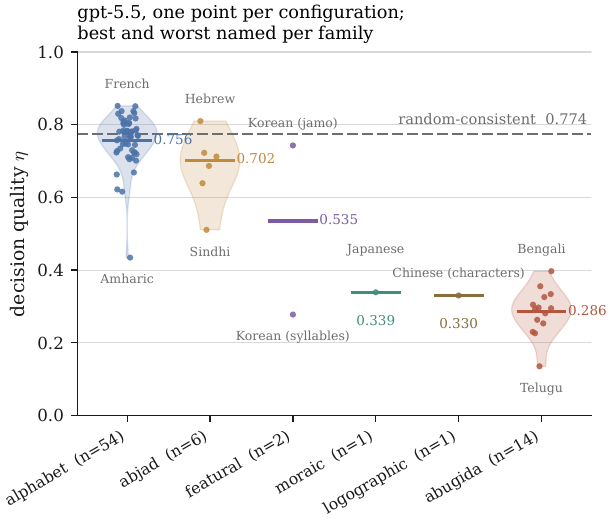}
\end{center}
\caption{\textbf{Decision quality $\eta$ by script family}, one point per configuration
for \BESTMODEL{}. The rule in each group is the family's pooled value. Violins are
drawn only where a family holds five or more configurations.}
\label{fig:script}
\end{figure}

Digraph density does not predict malformed guesses: Hungarian, with nine
digraphs, is malformed on $1.2\%$ of actions, Slovak (three) and Maltese (two) on
$0.0\%$. For abugidas the effect is real and lexical in origin. Pooled
decision quality falls from $0.795$ on the Latin core to $0.286$ across the
thirteen abugidas, while malformed rates stay between $4.6\%$ and $6.2\%$ and
out-of-vocabulary rises to $67.6\%$ on Telugu: the model segments the script and
does not know the words, which extends EXECUTE's Hindi
finding~\citep{edman2025executemultilingualbenchmarkllm} to thirteen abugidas.
Figure~\ref{fig:script} shows the effect is specific to abugidas, since abjads
reach $0.702$ despite omitting vowels, and the same Korean words score $0.745$ as
jamo and $0.280$ as syllable blocks.

\section{Limitations}
\label{sec:limitations}

We did not have our answer sets validated by native speakers and we report no
human baseline. Both require recruiting speakers of \NLANGS{} languages, which we
leave to follow-up work. The secrets are seeded, so human episodes can later be
paired against the model episodes reported here.

Our denominator is a greedy one-step maximiser instead of the dynamic-programming
policy, so distance from it is not distance from perfect play.
OPR@$\varepsilon$ depends on how much information a cell contains
(Section~\ref{sec:opr}), so it is comparable only over one fixed mix. Decision
quality does not, and every ranking here uses decision quality. Coverage is uneven,
and since failures correlate with cell difficulty, the exclusion is not neutral.

Our action budget limits some cells: at $n=2$ the environment returns five
distinct replies, so 27 cells cannot be solved within budget even by optimal
play, and the solve-rate ceiling is $97.0\%$ instead of $100\%$. Decision quality
is not affected by this, which is one concrete reason to prefer it over win rate.
We rank 29 of the \NCONFIGS{} configurations from Leipzig Wikipedia corpora
instead of subtitles, so their frequency estimates are not strictly comparable.
Excluding them leaves every arm below random-consistent
(Appendix~\ref{app:corpus}).

Re-rendering the position each turn (Section~\ref{sec:protocol}) is not how agents
are deployed, and a player able to reread its own reasoning might score higher.
Supplying the word list, or a code interpreter, would separate lexical knowledge
from deduction. We evaluate the setting people play in, where both come from the
player.

\section{Conclusion}
\label{sec:conclusion}
\label{sec:release}

Across \NMODELS{} models and \NVENDORS{} vendors, on \NLANGS{} languages, no
model played a single episode of a simple deductive word game without discarding
information it could have kept, and every arm scored below a simple algorithmic
policy that knows the word list and never contradicts its feedback. The models
lose by guessing outside the vocabulary and by contradicting feedback they were
given. Among consistent words, they choose better than that policy. By solve rate
the task looks nearly solved. By decision quality, measured against what was
available at each turn, the models are far from it.

That measurement is possible because the guess set equals the answer set, so the
most informative move is computable by enumeration. We draw secrets per episode and
never publish them as a fixed list, so the \NEPSARM{} episodes are one sample from the $259{,}497$ the mix admits, and a future
evaluation can draw a disjoint one. OPR@0, at $0.0\%$ for every model we ran,
will still separate models once OPR@1bit saturates.

We release our environment as \BENCHNAME{} at
\url{https://github.com/dmitrii-khizbullin/bulls_and_cows_77}. Our reward is dense,
normalised against a greedy per-turn optimum, and verifiable without a judge
model. The release fixes a training and validation split
(Section~\ref{sec:splits}).

\subsubsection*{Broader Impact Statement}
This work is evaluation methodology. We release no model, only word lists derived
from Wiktionary and Leipzig corpora under their licences. Because these corpora
are far richer for some languages than others, the benchmark carries that
asymmetry forward (Appendix~\ref{app:corpus}).

\bibliography{tmlr}

\begin{thebibliography}{85}
\providecommand{\natexlab}[1]{#1}
\providecommand{\url}[1]{\texttt{#1}}
\expandafter\ifx\csname urlstyle\endcsname\relax
  \providecommand{\doi}[1]{doi: #1}\else
  \providecommand{\doi}{doi: \begingroup \urlstyle{rm}\Url}\fi

\bibitem[Abadie et~al.(2023)Abadie, Athey, Imbens, and Wooldridge]{abadie2023}
Alberto Abadie, Susan Athey, Guido~W Imbens, and Jeffrey~M Wooldridge.
\newblock When should you adjust standard errors for clustering?
\newblock \emph{The Quarterly Journal of Economics}, 138\penalty0 (1):\penalty0
  1--35, October 2023.
\newblock ISSN 1531-4650.
\newblock \doi{10.1093/qje/qjac038}.
\newblock URL \url{http://dx.doi.org/10.1093/qje/qjac038}.

\bibitem[Abdulhai et~al.(2025)Abdulhai, White, Snell, Sun, Hong, Zhai, Xu, and
  Levine]{abdulhai2023lmrlgymbenchmarksmultiturn}
Marwa Abdulhai, Isadora White, Charlie~Victor Snell, Charles Sun, Joey Hong,
  Yuexiang Zhai, Kelvin Xu, and Sergey Levine.
\newblock {LMRL} gym: Benchmarks for multi-turn reinforcement learning with
  language models.
\newblock In Aarti Singh, Maryam Fazel, Daniel Hsu, Simon Lacoste{-}Julien,
  Felix Berkenkamp, Tegan Maharaj, Kiri Wagstaff, and Jerry Zhu (eds.),
  \emph{Forty-second International Conference on Machine Learning, {ICML} 2025,
  Vancouver, BC, Canada, July 13-19, 2025}, volume 267 of \emph{Proceedings of
  Machine Learning Research}. {PMLR} / OpenReview.net, 2025.
\newblock URL \url{https://proceedings.mlr.press/v267/abdulhai25a.html}.

\bibitem[Ahuja et~al.(2024)Ahuja, Aggarwal, Gumma, Watts, Sathe, Ochieng, Hada,
  Jain, Ahmed, Bali, and Sitaram]{megaverse}
Sanchit Ahuja, Divyanshu Aggarwal, Varun Gumma, Ishaan Watts, Ashutosh Sathe,
  Millicent Ochieng, Rishav Hada, Prachi Jain, Mohamed Ahmed, Kalika Bali, and
  Sunayana Sitaram.
\newblock {MEGAVERSE}: Benchmarking large language models across languages,
  modalities, models and tasks.
\newblock In Kevin Duh, Helena Gomez, and Steven Bethard (eds.),
  \emph{Proceedings of the 2024 Conference of the North American Chapter of the
  Association for Computational Linguistics: Human Language Technologies
  (Volume 1: Long Papers)}, pp.\  2598--2637, Mexico City, Mexico, June 2024.
  Association for Computational Linguistics.
\newblock \doi{10.18653/v1/2024.naacl-long.143}.
\newblock URL \url{https://aclanthology.org/2024.naacl-long.143/}.

\bibitem[AlRashed et~al.(2026)AlRashed, Wang, and
  Orabona]{alrashed-etal-2026-cards}
Sultan AlRashed, Jianghui Wang, and Francesco Orabona.
\newblock Cards against contamination: {TCG}-bench for difficulty-scalable
  multilingual {LLM} reasoning.
\newblock In Vera Demberg, Kentaro Inui, and Llu{\'i}s Marquez (eds.),
  \emph{Findings of the {A}ssociation for {C}omputational {L}inguistics: {EACL}
  2026}, pp.\  6710--6724, Rabat, Morocco, March 2026. Association for
  Computational Linguistics.
\newblock ISBN 979-8-89176-386-9.
\newblock \doi{10.18653/v1/2026.findings-eacl.353}.
\newblock URL \url{https://aclanthology.org/2026.findings-eacl.353/}.

\bibitem[Ayoobi et~al.(2026)Ayoobi, Armstrong, and
  Mukherjee]{ayoobi2026saythistokenizerbetrays}
Navid Ayoobi, Marcus~I Armstrong, and Arjun Mukherjee.
\newblock Say anything but this: When tokenizer betrays reasoning in llms,
  2026.
\newblock URL \url{https://arxiv.org/abs/2601.14658}.

\bibitem[Badola et~al.(2025)Badola, Simon, Hosseini, Carthy, Munkhdalai, Goyal,
  Kočiský, Upadhyay, Fatemi, and
  Kazemi]{badola2025multiturnpuzzlesevaluatinginteractive}
Kartikeya Badola, Jonathan Simon, Arian Hosseini, Sara Marie~Mc Carthy,
  Tsendsuren Munkhdalai, Abhimanyu Goyal, Tomáš Kočiský, Shyam Upadhyay,
  Bahare Fatemi, and Mehran Kazemi.
\newblock Multi-turn puzzles: Evaluating interactive reasoning and strategic
  dialogue in llms, 2025.
\newblock URL \url{https://arxiv.org/abs/2508.10142}.

\bibitem[Ball et~al.(2024)Ball, Chen, and
  Herley]{ball2024countllmsfixedeffectfallacy}
Thomas Ball, Shuo Chen, and Cormac Herley.
\newblock Can we count on llms? the fixed-effect fallacy and claims of {GPT-4}
  capabilities.
\newblock \emph{Trans. Mach. Learn. Res.}, 2024, 2024.
\newblock URL \url{https://openreview.net/forum?id=qt4d0EGZsK}.

\bibitem[Banatt et~al.(2024)Banatt, Cheng, Vaidyanath, and
  Hwu]{banatt2024wiltmultiturnmemorizationrobustinductive}
Eryk Banatt, Jonathan Cheng, Skanda Vaidyanath, and Tiffany Hwu.
\newblock Wilt: A multi-turn, memorization-robust inductive logic benchmark for
  llms, 2024.
\newblock URL \url{https://arxiv.org/abs/2410.10998}.

\bibitem[Bandarkar et~al.(2024)Bandarkar, Liang, Muller, Artetxe, Shukla, Husa,
  Goyal, Krishnan, Zettlemoyer, and Khabsa]{belebele}
Lucas Bandarkar, Davis Liang, Benjamin Muller, Mikel Artetxe, Satya~Narayan
  Shukla, Donald Husa, Naman Goyal, Abhinandan Krishnan, Luke Zettlemoyer, and
  Madian Khabsa.
\newblock The belebele benchmark: a parallel reading comprehension dataset in
  122 language variants.
\newblock In Lun-Wei Ku, Andre Martins, and Vivek Srikumar (eds.),
  \emph{Proceedings of the 62nd Annual Meeting of the Association for
  Computational Linguistics (Volume 1: Long Papers)}, pp.\  749--775, Bangkok,
  Thailand, August 2024. Association for Computational Linguistics.
\newblock \doi{10.18653/v1/2024.acl-long.44}.
\newblock URL \url{https://aclanthology.org/2024.acl-long.44/}.

\bibitem[Bean et~al.(2024)Bean, Hellsten, Mayne, Magomere, Chi, Chi, Hale, and
  Kirk]{bean2024lingolybenchmarkolympiadlevellinguistic}
Andrew~M. Bean, Simi Hellsten, Harry Mayne, Jabez Magomere, Ethan Chi, Ryan
  Chi, Scott Hale, and Hannah~Rose Kirk.
\newblock {LINGOLY:} {A} benchmark of olympiad-level linguistic reasoning
  puzzles in low resource and extinct languages.
\newblock In Amir Globersons, Lester Mackey, Danielle Belgrave, Angela Fan,
  Ulrich Paquet, Jakub~M. Tomczak, and Cheng Zhang (eds.), \emph{Advances in
  Neural Information Processing Systems 37: Annual Conference on Neural
  Information Processing Systems 2024, NeurIPS 2024, Vancouver, BC, Canada,
  December 10 - 15, 2024}, 2024.
\newblock URL
  \url{http://papers.nips.cc/paper\_files/paper/2024/hash/2e43584b7d7b32fb6b2aa83b32dbbb20-Abstract-Datasets\_and\_Benchmarks\_Track.html}.

\bibitem[Beeler(1971)]{Beeler1971InformationTA}
M.~Beeler.
\newblock Information theory and the game of jotto.
\newblock 1971.

\bibitem[Bertolazzi et~al.(2023)Bertolazzi, Mazzaccara, Merlo, and
  Bernardi]{bertolazzi-etal-2023-chatgpts}
Leonardo Bertolazzi, Davide Mazzaccara, Filippo Merlo, and Raffaella Bernardi.
\newblock {C}hat{GPT}{'}s information seeking strategy: Insights from the
  20-questions game.
\newblock In C.~Maria Keet, Hung-Yi Lee, and Sina Zarrie{\ss} (eds.),
  \emph{Proceedings of the 16th International Natural Language Generation
  Conference}, pp.\  153--162, Prague, Czechia, September 2023. Association for
  Computational Linguistics.
\newblock \doi{10.18653/v1/2023.inlg-main.11}.
\newblock URL \url{https://aclanthology.org/2023.inlg-main.11/}.

\bibitem[Bertolazzi et~al.(2026)Bertolazzi, Tentori, and
  Bernardi]{bertolazzi2026falsifybenchevaluatinginductivereasoning}
Leonardo Bertolazzi, Katya Tentori, and Raffaella Bernardi.
\newblock Falsifybench: Evaluating inductive reasoning in llms with rule
  discovery games, 2026.
\newblock URL \url{https://arxiv.org/abs/2606.04751}.

\bibitem[Bertsimas \& Paskov(2025)Bertsimas and Paskov]{bertsimas}
Dimitris Bertsimas and Alex Paskov.
\newblock An exact solution to wordle.
\newblock \emph{Operations Research}, 73\penalty0 (3):\penalty0 1384--1394, May
  2025.
\newblock ISSN 1526-5463.
\newblock \doi{10.1287/opre.2022.0434}.
\newblock URL \url{http://dx.doi.org/10.1287/opre.2022.0434}.

\bibitem[Beyer et~al.(2024)Beyer, Chalamalasetti, Hakimov, Madureira, Sadler,
  and Schlangen]{beyer2024clembench2024challengingdynamiccomplementary}
Anne Beyer, Kranti Chalamalasetti, Sherzod Hakimov, Brielen Madureira, Philipp
  Sadler, and David Schlangen.
\newblock clembench-2024: A challenging, dynamic, complementary, multilingual
  benchmark and underlying flexible framework for llms as multi-action agents,
  2024.
\newblock URL \url{https://arxiv.org/abs/2405.20859}.

\bibitem[Bruun \& Smart(2025)Bruun and
  Smart]{bruun2025multizebralogicmultilinguallogicalreasoning}
Sofie~Helene Bruun and Dan~Saattrup Smart.
\newblock Multizebralogic: A multilingual logical reasoning benchmark, 2025.
\newblock URL \url{https://arxiv.org/abs/2511.03553}.

\bibitem[Chalamalasetti et~al.(2023)Chalamalasetti, G{\"{o}}tze, Hakimov,
  Madureira, Sadler, and Schlangen]{chalamalasetti2023clembenchusinggameplay}
Kranti Chalamalasetti, Jana G{\"{o}}tze, Sherzod Hakimov, Brielen Madureira,
  Philipp Sadler, and David Schlangen.
\newblock clembench: Using game play to evaluate chat-optimized language models
  as conversational agents.
\newblock In Houda Bouamor, Juan Pino, and Kalika Bali (eds.),
  \emph{Proceedings of the 2023 Conference on Empirical Methods in Natural
  Language Processing, {EMNLP} 2023, Singapore, December 6-10, 2023}, pp.\
  11174--11219. Association for Computational Linguistics, 2023.
\newblock \doi{10.18653/V1/2023.EMNLP-MAIN.689}.
\newblock URL \url{https://doi.org/10.18653/v1/2023.emnlp-main.689}.

\bibitem[Chang et~al.(2025)Chang, Arnett, Sadallah,
  et~al.]{chang2025globalpiqaevaluatingcommonsense}
Tyler~A. Chang, Catherine Arnett, Abdelrahman Sadallah, et~al.
\newblock Global piqa: Evaluating commonsense reasoning across 100+ languages
  and cultures, 2025.
\newblock URL \url{https://arxiv.org/abs/2510.24081}.

\bibitem[Clark(1973)]{Clark_1973}
Herbert~H. Clark.
\newblock The language-as-fixed-effect fallacy: A critique of language
  statistics in psychological research.
\newblock \emph{Journal of Verbal Learning and Verbal Behavior}, 12\penalty0
  (4):\penalty0 335--359, August 1973.
\newblock ISSN 0022-5371.
\newblock \doi{10.1016/s0022-5371(73)80014-3}.
\newblock URL \url{http://dx.doi.org/10.1016/s0022-5371(73)80014-3}.

\bibitem[DeepSeek-AI et~al.(2026)DeepSeek-AI, Xu, Lin,
  et~al.]{deepseekai2026deepseekv4highlyefficientmilliontoken}
DeepSeek-AI, Anyi Xu, Bangcai Lin, et~al.
\newblock Deepseek-v4: Towards highly efficient million-token context
  intelligence, 2026.
\newblock URL \url{https://arxiv.org/abs/2606.19348}.

\bibitem[Dementieva et~al.(2026)Dementieva, Babakov, Hämmerl, Alimova,
  Libovický, Okabe, Baisbay, Edman, Inomkhujaev, Karamolegkou, Lango, Özer,
  Selic, Swain, Temesgen, Weisberg, and Fraser]{pluramath}
Daryna Dementieva, Nikolay Babakov, Kathy Hämmerl, Ilseyar Alimova, Jindřich
  Libovický, Shu Okabe, Miras Baisbay, Lukas Edman, Abrorkhon Inomkhujaev,
  Antonia Karamolegkou, Mateusz Lango, Volkan Özer, Nikola Selic, Subhankar
  Swain, Tsedeniya~Kinfe Temesgen, Galit~Bary Weisberg, and Alexander Fraser.
\newblock Pluramath: Extending mathematical reasoning evaluation beyond
  high-resource languages, 2026.
\newblock URL \url{https://arxiv.org/abs/2607.05992}.

\bibitem[Dobler et~al.(2026)Dobler, Lehnerer, Scozzafava, Janke, and
  Ali]{dobler2026multilingualreasoninggymmultilingual}
Konstantin Dobler, Simon Lehnerer, Federico Scozzafava, Jonathan Janke, and
  Mohamed Ali.
\newblock Multilingual reasoning gym: Multilingual scaling of procedural
  reasoning environments, 2026.
\newblock URL \url{https://arxiv.org/abs/2603.10793}.

\bibitem[Dror et~al.(2017)Dror, Baumer, Bogomolov, and
  Reichart]{dror-etal-2017-replicability}
Rotem Dror, Gili Baumer, Marina Bogomolov, and Roi Reichart.
\newblock Replicability analysis for natural language processing: Testing
  significance with multiple datasets.
\newblock \emph{Transactions of the Association for Computational Linguistics},
  5:\penalty0 471--486, 2017.
\newblock \doi{10.1162/tacl_a_00074}.
\newblock URL \url{https://aclanthology.org/Q17-1033/}.

\bibitem[Dror et~al.(2018)Dror, Baumer, Shlomov, and
  Reichart]{dror-etal-2018-hitchhikers}
Rotem Dror, Gili Baumer, Segev Shlomov, and Roi Reichart.
\newblock The hitchhiker{'}s guide to testing statistical significance in
  natural language processing.
\newblock In Iryna Gurevych and Yusuke Miyao (eds.), \emph{Proceedings of the
  56th Annual Meeting of the Association for Computational Linguistics (Volume
  1: Long Papers)}, pp.\  1383--1392, Melbourne, Australia, July 2018.
  Association for Computational Linguistics.
\newblock \doi{10.18653/v1/P18-1128}.
\newblock URL \url{https://aclanthology.org/P18-1128/}.

\bibitem[Edman et~al.(2025)Edman, Schmid, and
  Fraser]{edman2025executemultilingualbenchmarkllm}
Lukas Edman, Helmut Schmid, and Alexander Fraser.
\newblock {EXECUTE:} {A} multilingual benchmark for {LLM} token understanding.
\newblock In Wanxiang Che, Joyce Nabende, Ekaterina Shutova, and Mohammad~Taher
  Pilehvar (eds.), \emph{Findings of the Association for Computational
  Linguistics, {ACL} 2025, Vienna, Austria, July 27 - August 1, 2025}, volume
  {ACL} 2025 of \emph{Findings of {ACL}}, pp.\  1878--1887. Association for
  Computational Linguistics, 2025.
\newblock \doi{10.18653/V1/2025.FINDINGS-ACL.95}.
\newblock URL \url{https://doi.org/10.18653/v1/2025.findings-acl.95}.

\bibitem[Fabbri et~al.(2025)Fabbri, Mares, Flores, Mankikar, Hernandez, Lee,
  Liu, and Xing]{multinrc}
Alexander~R. Fabbri, Diego Mares, Jorge Flores, Meher Mankikar, Ernesto
  Hernandez, Dean Lee, Bing Liu, and Chen Xing.
\newblock Multinrc: A challenging and native multilingual reasoning evaluation
  benchmark for llms, 2025.
\newblock URL \url{https://arxiv.org/abs/2507.17476}.

\bibitem[Fan et~al.(2024)Fan, Hua, Li, Ling, and
  Zhang]{fan2024nphardevaldynamicbenchmarkreasoning}
Lizhou Fan, Wenyue Hua, Lingyao Li, Haoyang Ling, and Yongfeng Zhang.
\newblock Nphardeval: Dynamic benchmark on reasoning ability of large language
  models via complexity classes.
\newblock In Lun{-}Wei Ku, Andre Martins, and Vivek Srikumar (eds.),
  \emph{Proceedings of the 62nd Annual Meeting of the Association for
  Computational Linguistics (Volume 1: Long Papers), {ACL} 2024, Bangkok,
  Thailand, August 11-16, 2024}, pp.\  4092--4114. Association for
  Computational Linguistics, 2024.
\newblock \doi{10.18653/V1/2024.ACL-LONG.225}.
\newblock URL \url{https://doi.org/10.18653/v1/2024.acl-long.225}.

\bibitem[Ganzfried(2011)]{ganzfried2016computingstronggametheoreticstrategies}
Sam Ganzfried.
\newblock Computing strong game-theoretic strategies in jotto.
\newblock In H.~Jaap van~den Herik and Aske Plaat (eds.), \emph{Advances in
  Computer Games - 13th International Conference, {ACG} 2011, Tilburg, The
  Netherlands, November 20-22, 2011, Revised Selected Papers}, volume 7168 of
  \emph{Lecture Notes in Computer Science}, pp.\  282--294. Springer, 2011.
\newblock \doi{10.1007/978-3-642-31866-5\_24}.
\newblock URL \url{https://doi.org/10.1007/978-3-642-31866-5\_24}.

\bibitem[Goddard(2004)]{zbMATH02148779}
Wayne Goddard.
\newblock Mastermind revisited.
\newblock \emph{J. Comb. Math. Comb. Comput.}, 51:\penalty0 215--220, 2004.
\newblock ISSN 0835-3026.

\bibitem[Golde et~al.(2025)Golde, Haller, Barth, and
  Akbik]{golde2025mastermindevalsimplescalablereasoning}
Jonas Golde, Patrick Haller, Fabio Barth, and Alan Akbik.
\newblock Mastermindeval: A simple but scalable reasoning benchmark, 2025.
\newblock URL \url{https://arxiv.org/abs/2503.05891}.

\bibitem[Grand et~al.(2024)Grand, Pepe, Andreas, and
  Tenenbaum]{grand2024looselipssinkships}
Gabriel Grand, Valerio Pepe, Jacob Andreas, and Joshua~B. Tenenbaum.
\newblock Loose {LIPS} sink ships: Asking questions in battleship with
  language-informed program sampling.
\newblock In Larissa~K. Samuelson, Stefan Frank, Mariya Toneva, Allyson Mackey,
  and Eliot Hazeltine (eds.), \emph{Proceedings of the 46th Annual Meeting of
  the Cognitive Science Society, CogSci 2024, Rotterdam, The Netherlands, July
  24-27, 2024}. cognitivesciencesociety.org, 2024.
\newblock URL \url{https://escholarship.org/uc/item/6gx0t2wj}.

\bibitem[Grand et~al.(2025)Grand, Pepe, Andreas, and
  Tenenbaum]{grand2025shootfirstaskquestions}
Gabriel Grand, Valerio Pepe, Jacob Andreas, and Joshua~B. Tenenbaum.
\newblock Shoot first, ask questions later? building rational agents that
  explore and act like people, 2025.
\newblock URL \url{https://arxiv.org/abs/2510.20886}.

\bibitem[Guerra{-}Solano et~al.(2025)Guerra{-}Solano, Li, and
  Li]{guerrasolano2025thinkgloballygrouplocally}
C{\'{e}}sar Guerra{-}Solano, Zhuochun Li, and Xiang~Lorraine Li.
\newblock Think globally, group locally: Evaluating llms using multi-lingual
  word grouping games.
\newblock In Christos Christodoulopoulos, Tanmoy Chakraborty, Carolyn Rose, and
  Violet Peng (eds.), \emph{Proceedings of the 2025 Conference on Empirical
  Methods in Natural Language Processing, {EMNLP} 2025, Suzhou, China, November
  4-9, 2025}, pp.\  20144--20165. Association for Computational Linguistics,
  2025.
\newblock \doi{10.18653/V1/2025.EMNLP-MAIN.1019}.
\newblock URL \url{https://doi.org/10.18653/v1/2025.emnlp-main.1019}.

\bibitem[Guertler et~al.(2025)Guertler, Cheng, Yu, Liu, Choshen, and
  Tan]{guertler2025textarena}
Leon Guertler, Bobby Cheng, Simon Yu, Bo~Liu, Leshem Choshen, and Cheston Tan.
\newblock Textarena, 2025.
\newblock URL \url{https://arxiv.org/abs/2504.11442}.

\bibitem[Han et~al.(2026)Han, Zhang, Chen, Liu, Pechenizkiy, Fang, and
  Zheng]{mubench}
Wenhan Han, Yifan Zhang, Zhixun Chen, Binbin Liu, Mykola Pechenizkiy, Meng
  Fang, and Yin Zheng.
\newblock Mubench: Assessment of multilingual capabilities of large language
  models across 61 languages.
\newblock In Maria Liakata, Viviane~P. Moreira, Jiajun Zhang, and David Jurgens
  (eds.), \emph{Findings of the Association for Computational Linguistics,
  {ACL} 2026, San Diego, California, United States, July 2-7, 2026}, pp.\
  16163--16192. Association for Computational Linguistics, 2026.
\newblock \doi{10.18653/V1/2026.FINDINGS-ACL.794}.
\newblock URL \url{https://doi.org/10.18653/v1/2026.findings-acl.794}.

\bibitem[Heineman et~al.(2025)Heineman, Hofmann, Magnusson, Gu, Smith,
  Hajishirzi, Lo, and Dodge]{heineman2025}
David Heineman, Valentin Hofmann, Ian Magnusson, Yuling Gu, Noah~A. Smith,
  Hanna Hajishirzi, Kyle Lo, and Jesse Dodge.
\newblock Signal and noise: {A} framework for reducing uncertainty in language
  model evaluation.
\newblock In Danielle Belgrave, Cheng Zhang, Laura~N. Montoya, Hsuan{-}Tien
  Lin, Razvan Pascanu, Piotr Koniusz, Marzyeh Ghassemi, Nancy Chen, Iv{\'{a}}n
  Vladimir~Meza Ru{\'{\i}}z, and Arturo Loaiza{-}Bonilla (eds.), \emph{Advances
  in Neural Information Processing Systems 38: Annual Conference on Neural
  Information Processing Systems 2025, NeurIPS 2025, San Diego, CA, USA,
  December 2-7, 2025 / Mexico City, Mexico, November 30 - December 5, 2025},
  2025.
\newblock URL
  \url{http://papers.nips.cc/paper\_files/paper/2025/hash/18b3b2947174ae9b1a8fc91ff89f4eb6-Abstract-Conference.html}.

\bibitem[Jaeger et~al.(2011)Jaeger, Graff, Croft, and Pontillo]{Jaeger_2011}
T.~Florian Jaeger, Peter Graff, William Croft, and Daniel Pontillo.
\newblock Mixed effect models for genetic and areal dependencies in linguistic
  typology.
\newblock \emph{Linguistic Typology}, 15\penalty0 (2), January 2011.
\newblock ISSN 1613-415X.
\newblock \doi{10.1515/lity.2011.021}.
\newblock URL \url{http://dx.doi.org/10.1515/lity.2011.021}.

\bibitem[Kargaran et~al.(2026)Kargaran, Nikeghbal, Diesner, Yvon, and
  Schütze]{kargaran2026glotocrbenchocrmodels}
Amir~Hossein Kargaran, Nafiseh Nikeghbal, Jana Diesner, François Yvon, and
  Hinrich Schütze.
\newblock Glotocr bench: Ocr models still struggle beyond a handful of unicode
  scripts, 2026.
\newblock URL \url{https://arxiv.org/abs/2604.12978}.

\bibitem[Kim et~al.(2026)Kim, Park, Atalay, and
  Lee]{kim2026scriptsubcharactercompositionalrepresentation}
SungHo Kim, Juhyeong Park, Eda Atalay, and SangKeun Lee.
\newblock Script: A subcharacter compositional representation injection module
  for korean pre-trained language models, 2026.
\newblock URL \url{https://arxiv.org/abs/2604.12377}.

\bibitem[Knuth(1977)]{zbMATH03559318}
Donald~E. Knuth.
\newblock The computer as master mind.
\newblock \emph{J. Recreat. Math.}, 9:\penalty0 1--6, 1977.
\newblock ISSN 0022-412X.

\bibitem[Kooi(2005)]{DBLP:journals/icga/Kooi05}
Barteld~P. Kooi.
\newblock Yet another mastermind strategy.
\newblock \emph{{ICGA} J.}, 28\penalty0 (1):\penalty0 13--20, 2005.

\bibitem[Kotawala(2026)]{kotawala2026}
Anany Kotawala.
\newblock Resolution diagnostics for paired llm evaluation, 2026.
\newblock URL \url{https://arxiv.org/abs/2605.30315}.

\bibitem[Koyama \& Lai(1993)Koyama and Lai]{zbMATH00599564}
Kenji Koyama and Tony~W. Lai.
\newblock An optimal mastermind strategy.
\newblock \emph{J. Recreat. Math.}, 25\penalty0 (4):\penalty0 251--256, 1993.
\newblock ISSN 0022-412X.

\bibitem[Kreutzer et~al.(2022)Kreutzer, Caswell, Wang, Wahab, van Esch,
  Ulzii-Orshikh, Tapo, Subramani, Sokolov, Sikasote, Setyawan, Sarin, Samb,
  Sagot, Rivera, Rios, Papadimitriou, Osei, Suarez, Orife, Ogueji, Rubungo,
  Nguyen, M{\"u}ller, M{\"u}ller, Muhammad, Muhammad, Mnyakeni, Mirzakhalov,
  Matangira, Leong, Lawson, Kudugunta, Jernite, Jenny, Firat, Dossou, Dlamini,
  de~Silva, {\c{C}}abuk~Ball{\i}, Biderman, Battisti, Baruwa, Bapna, Baljekar,
  Azime, Awokoya, Ataman, Ahia, Ahia, Agrawal, and
  Adeyemi]{kreutzer-etal-2022-quality}
Julia Kreutzer, Isaac Caswell, Lisa Wang, Ahsan Wahab, Daan van Esch,
  Nasanbayar Ulzii-Orshikh, Allahsera Tapo, Nishant Subramani, Artem Sokolov,
  Claytone Sikasote, Monang Setyawan, Supheakmungkol Sarin, Sokhar Samb,
  Beno{\^i}t Sagot, Clara Rivera, Annette Rios, Isabel Papadimitriou, Salomey
  Osei, Pedro~Ortiz Suarez, Iroro Orife, Kelechi Ogueji, Andre~Niyongabo
  Rubungo, Toan~Q. Nguyen, Mathias M{\"u}ller, Andr{\'e} M{\"u}ller,
  Shamsuddeen~Hassan Muhammad, Nanda Muhammad, Ayanda Mnyakeni, Jamshidbek
  Mirzakhalov, Tapiwanashe Matangira, Colin Leong, Nze Lawson, Sneha Kudugunta,
  Yacine Jernite, Mathias Jenny, Orhan Firat, Bonaventure F.~P. Dossou, Sakhile
  Dlamini, Nisansa de~Silva, Sakine {\c{C}}abuk~Ball{\i}, Stella Biderman,
  Alessia Battisti, Ahmed Baruwa, Ankur Bapna, Pallavi Baljekar, Israel~Abebe
  Azime, Ayodele Awokoya, Duygu Ataman, Orevaoghene Ahia, Oghenefego Ahia,
  Sweta Agrawal, and Mofetoluwa Adeyemi.
\newblock Quality at a glance: An audit of web-crawled multilingual datasets.
\newblock \emph{Transactions of the Association for Computational Linguistics},
  10:\penalty0 50--72, 2022.
\newblock \doi{10.1162/tacl_a_00447}.
\newblock URL \url{https://aclanthology.org/2022.tacl-1.4/}.

\bibitem[Kreutzer et~al.(2025)Kreutzer, Briakou, Agrawal, Fadaee, and
  Tom]{kreutzer2025dejavumultilingualllm}
Julia Kreutzer, Eleftheria Briakou, Sweta Agrawal, Marzieh Fadaee, and Kocmi
  Tom.
\newblock D\'ej\`a vu: Multilingual llm evaluation through the lens of machine
  translation evaluation, 2025.
\newblock URL \url{https://arxiv.org/abs/2504.11829}.

\bibitem[Li et~al.(2025)Li, Bao, Ma, Li, Wang, Men, Zhang, Feng, and
  Liu]{mtrbench}
Xiaoyuan Li, Keqin Bao, Yubo Ma, Moxin Li, Wenjie Wang, Rui Men, Yichang Zhang,
  Fuli Feng, and Dayiheng Liu.
\newblock Mtr-bench: A comprehensive benchmark for multi-turn reasoning
  evaluation, 2025.
\newblock URL \url{https://arxiv.org/abs/2505.17123}.

\bibitem[Lin et~al.(2025)Lin, Bras, Richardson, Sabharwal, Poovendran, Clark,
  and Choi]{lin2025zebralogicscalinglimitsllms}
Bill~Yuchen Lin, Ronan~Le Bras, Kyle Richardson, Ashish Sabharwal, Radha
  Poovendran, Peter Clark, and Yejin Choi.
\newblock Zebralogic: On the scaling limits of llms for logical reasoning.
\newblock In Aarti Singh, Maryam Fazel, Daniel Hsu, Simon Lacoste{-}Julien,
  Felix Berkenkamp, Tegan Maharaj, Kiri Wagstaff, and Jerry Zhu (eds.),
  \emph{Forty-second International Conference on Machine Learning, {ICML} 2025,
  Vancouver, BC, Canada, July 13-19, 2025}, volume 267 of \emph{Proceedings of
  Machine Learning Research}. {PMLR} / OpenReview.net, 2025.
\newblock URL \url{https://proceedings.mlr.press/v267/lin25i.html}.

\bibitem[McFadyen et~al.(2026)McFadyen, Jorgensen, Coppock, Wei, and
  Ududec]{mcfadyen2026inferencecomputeshapesfrontier}
Jessica McFadyen, Ole Jorgensen, Harry Coppock, Kevin Wei, and Cozmin Ududec.
\newblock How inference compute shapes frontier llm evaluation, 2026.
\newblock URL \url{https://arxiv.org/abs/2606.17930}.

\bibitem[Meder et~al.(2019)Meder, Nelson, Jones, and Ruggeri]{Meder_2019}
Bj{\"o}rn Meder, Jonathan~D. Nelson, Matt Jones, and Azzurra Ruggeri.
\newblock Stepwise versus globally optimal search in children and adults.
\newblock \emph{Cognition}, 191:\penalty0 103965, October 2019.
\newblock ISSN 0010-0277.
\newblock \doi{10.1016/j.cognition.2019.05.002}.
\newblock URL \url{http://dx.doi.org/10.1016/j.cognition.2019.05.002}.

\bibitem[Mielke et~al.(2019)Mielke, Cotterell, Gorman, Roark, and
  Eisner]{mielke2020kindlanguagehardlanguagemodel}
Sabrina~J. Mielke, Ryan Cotterell, Kyle Gorman, Brian Roark, and Jason Eisner.
\newblock What kind of language is hard to language-model?
\newblock In Anna Korhonen, David Traum, and Llu{\'i}s M{\`a}rquez (eds.),
  \emph{Proceedings of the 57th Annual Meeting of the Association for
  Computational Linguistics}, pp.\  4975--4989, Florence, Italy, July 2019.
  Association for Computational Linguistics.
\newblock \doi{10.18653/v1/P19-1491}.
\newblock URL \url{https://aclanthology.org/P19-1491/}.

\bibitem[Miller(2024)]{miller2024}
Evan Miller.
\newblock Adding error bars to evals: A statistical approach to language model
  evaluations, 2024.
\newblock URL \url{https://arxiv.org/abs/2411.00640}.

\bibitem[Nelson et~al.(2014)Nelson, Divjak, Gudmundsdottir, Martignon, and
  Meder]{Nelson_2014}
Jonathan~D. Nelson, Bojana Divjak, Gudny Gudmundsdottir, Laura~F. Martignon,
  and Bj{\"o}rn Meder.
\newblock Children's sequential information search is sensitive to
  environmental probabilities.
\newblock \emph{Cognition}, 130\penalty0 (1):\penalty0 74--80, January 2014.
\newblock ISSN 0010-0277.
\newblock \doi{10.1016/j.cognition.2013.09.007}.
\newblock URL \url{http://dx.doi.org/10.1016/j.cognition.2013.09.007}.

\bibitem[Neuwirth(1982)]{Neuwirth_1982}
E.~Neuwirth.
\newblock Some strategies for mastermind.
\newblock \emph{Zeitschrift für Operations Research}, 26\penalty0
  (1):\penalty0 B257--B278, December 1982.
\newblock ISSN 1432-5217.
\newblock \doi{10.1007/bf01917147}.
\newblock URL \url{http://dx.doi.org/10.1007/BF01917147}.

\bibitem[Ozelim \& Zenil(2026)Ozelim and
  Zenil]{ozelim2026measuringincontextalgorithmicreasoning}
Luan Ozelim and Hector Zenil.
\newblock Measuring in-context algorithmic reasoning in language models against
  an exact bayes-optimal reference, 2026.
\newblock URL \url{https://arxiv.org/abs/2608.01575}.

\bibitem[Park et~al.(2025)Park, Kim, Choi, Kim, Lee, Lee, Park, Lee, Hwang,
  Ahn, Mahabaleshwarkar, Kartal, Biswas, Suhara, Lee, and
  Cho]{park2025orakfoundationalbenchmarktraining}
Dongmin Park, Minkyu Kim, Beongjun Choi, Junhyuck Kim, Keon Lee, Jonghyun Lee,
  Inkyu Park, Byeong-Uk Lee, Jaeyoung Hwang, Jaewoo Ahn, Ameya~S.
  Mahabaleshwarkar, Bilal Kartal, Pritam Biswas, Yoshi Suhara, Kangwook Lee,
  and Jaewoong Cho.
\newblock Orak: A foundational benchmark for training and evaluating llm agents
  on diverse video games, 2025.
\newblock URL \url{https://arxiv.org/abs/2506.03610}.

\bibitem[Petrov et~al.(2023)Petrov, Malfa, Torr, and
  Bibi]{petrov2023languagemodeltokenizersintroduce}
Aleksandar Petrov, Emanuele~La Malfa, Philip H.~S. Torr, and Adel Bibi.
\newblock Language model tokenizers introduce unfairness between languages.
\newblock In Alice Oh, Tristan Naumann, Amir Globerson, Kate Saenko, Moritz
  Hardt, and Sergey Levine (eds.), \emph{Advances in Neural Information
  Processing Systems 36: Annual Conference on Neural Information Processing
  Systems 2023, NeurIPS 2023, New Orleans, LA, USA, December 10 - 16, 2023},
  2023.
\newblock URL
  \url{http://papers.nips.cc/paper\_files/paper/2023/hash/74bb24dca8334adce292883b4b651eda-Abstract-Conference.html}.

\bibitem[Ploeger et~al.(2024)Ploeger, Poelman, de~Lhoneux, and
  Bjerva]{ploeger2024typologicaldiversitynlp}
Esther Ploeger, Wessel Poelman, Miryam de~Lhoneux, and Johannes Bjerva.
\newblock What is ``typological diversity'' in {NLP}?
\newblock In Yaser Al-Onaizan, Mohit Bansal, and Yun-Nung Chen (eds.),
  \emph{Proceedings of the 2024 Conference on Empirical Methods in Natural
  Language Processing}, pp.\  5681--5700, Miami, Florida, USA, November 2024.
  Association for Computational Linguistics.
\newblock \doi{10.18653/v1/2024.emnlp-main.326}.
\newblock URL \url{https://aclanthology.org/2024.emnlp-main.326/}.

\bibitem[Riezler \& Maxwell(2005)Riezler and Maxwell]{riezler2005}
Stefan Riezler and John~T. Maxwell.
\newblock On some pitfalls in automatic evaluation and significance testing for
  {MT}.
\newblock In Jade Goldstein, Alon Lavie, Chin-Yew Lin, and Clare Voss (eds.),
  \emph{Proceedings of the {ACL} Workshop on Intrinsic and Extrinsic Evaluation
  Measures for Machine Translation and/or Summarization}, pp.\  57--64, Ann
  Arbor, Michigan, June 2005. Association for Computational Linguistics.
\newblock URL \url{https://aclanthology.org/W05-0908/}.

\bibitem[Romanou et~al.(2025)Romanou, Foroutan, Sotnikova, Chen, Nelaturu,
  Singh, Maheshwary, Altomare, Haggag, Schlag, Fadaee, Hooker, Bosselut, A,
  Amayuelas, Amirudin, Aryabumi, Boiko, Chang, Chim, Cohen, Dalmia, Diress,
  Duwal, Dzenhaliou, Florez, Farestam, Imperial, Islam, Isotalo,
  Jabbarishiviari, Karlsson, Khalilov, Klamm, Koto, Krzeminski, de~Melo,
  Montariol, Nan, Niklaus, Novikova, Obando{-}Ceron, Paul, Ploeger, Purbey,
  Rajwal, Ravi, Rydell, Santhosh, Sharma, Skenduli, Moakhar, Moakhar, Tamir,
  Tarun, Wasi, Weerasinghe, Yilmaz, and
  Zhang]{romanou2024includeevaluatingmultilinguallanguage}
Angelika Romanou, Negar Foroutan, Anna Sotnikova, Zeming Chen, Sree~Harsha
  Nelaturu, Shivalika Singh, Rishabh Maheshwary, Micol Altomare, Mohamed~A.
  Haggag, Imanol Schlag, Marzieh Fadaee, Sara Hooker, Antoine Bosselut, Snegha
  A, Alfonso Amayuelas, Azril~Hafizi Amirudin, Viraat Aryabumi, Danylo Boiko,
  Michael Chang, Jenny Chim, Gal Cohen, Aditya~Kumar Dalmia, Abraham Diress,
  Sharad Duwal, Daniil Dzenhaliou, Daniel Fernando~Erazo Florez, Fabian
  Farestam, Joseph~Marvin Imperial, Shayekh~Bin Islam, Perttu Isotalo, Maral
  Jabbarishiviari, B{\"{o}}rje~F. Karlsson, Eldar Khalilov, Christopher Klamm,
  Fajri Koto, Dominik Krzeminski, Gabriel~Adriano de~Melo, Syrielle Montariol,
  Yiyang Nan, Joel Niklaus, Jekaterina Novikova, Johan~Samir Obando{-}Ceron,
  Debjit Paul, Esther Ploeger, Jebish Purbey, Swati Rajwal, Selvan~Sunitha
  Ravi, Sara Rydell, Roshan Santhosh, Drishti Sharma, Marjana~Prifti Skenduli,
  Arshia~Soltani Moakhar, Bardia~Soltani Moakhar, Ran Tamir, Ayush~Kumar Tarun,
  Azmine~Toushik Wasi, Thenuka~Ovin Weerasinghe, Serhan Yilmaz, and Mike Zhang.
\newblock {INCLUDE:} evaluating multilingual language understanding with
  regional knowledge.
\newblock In \emph{The Thirteenth International Conference on Learning
  Representations, {ICLR} 2025, Singapore, April 24-28, 2025}. OpenReview.net,
  2025.
\newblock URL \url{https://openreview.net/forum?id=k3gCieTXeY}.

\bibitem[Ruder et~al.(2023)Ruder, Clark, Gutkin, Kale, Ma, Nicosia, Rijhwani,
  Riley, Sarr, Wang, Wieting, Gupta, Katanova, Kirov, Dickinson, Roark,
  Samanta, Tao, Adelani, Axelrod, Caswell, Cherry, Garrette, Ingle, Johnson,
  Panteleev, and Talukdar]{xtremeup}
Sebastian Ruder, Jonathan~H. Clark, Alexander Gutkin, Mihir Kale, Min Ma,
  Massimo Nicosia, Shruti Rijhwani, Parker Riley, Jean-Michel~A. Sarr, Xinyi
  Wang, John Wieting, Nitish Gupta, Anna Katanova, Christo Kirov, Dana~L.
  Dickinson, Brian Roark, Bidisha Samanta, Connie Tao, David~I. Adelani, Vera
  Axelrod, Isaac Caswell, Colin Cherry, Dan Garrette, Reeve Ingle, Melvin
  Johnson, Dmitry Panteleev, and Partha Talukdar.
\newblock {XTREME}-{UP}: A user-centric scarce-data benchmark for
  under-represented languages.
\newblock In Houda Bouamor, Juan Pino, and Kalika Bali (eds.), \emph{Findings
  of the Association for Computational Linguistics: EMNLP 2023}, pp.\
  1856--1884, Singapore, December 2023. Association for Computational
  Linguistics.
\newblock \doi{10.18653/v1/2023.findings-emnlp.125}.
\newblock URL \url{https://aclanthology.org/2023.findings-emnlp.125/}.

\bibitem[Ruggeri et~al.(2016)Ruggeri, Lombrozo, Griffiths, and
  Xu]{Ruggeri_2016}
Azzurra Ruggeri, Tania Lombrozo, Thomas~L. Griffiths, and Fei Xu.
\newblock Sources of developmental change in the efficiency of information
  search.
\newblock \emph{Developmental Psychology}, 52\penalty0 (12):\penalty0
  2159--2173, December 2016.
\newblock ISSN 0012-1649.
\newblock \doi{10.1037/dev0000240}.
\newblock URL \url{http://dx.doi.org/10.1037/dev0000240}.

\bibitem[Singh et~al.(2026)Singh, Fry, Perelman,
  et~al.]{singh2026openaigpt5card}
Aaditya Singh, Adam Fry, Adam Perelman, et~al.
\newblock Openai gpt-5 system card, 2026.
\newblock URL \url{https://arxiv.org/abs/2601.03267}.

\bibitem[Singh et~al.(2024)Singh, Vargus, D'souza, Karlsson, Mahendiran, Ko,
  Shandilya, Patel, Mataciunas, O'Mahony, Zhang, Hettiarachchi, Wilson,
  Machado, Moura, Krzeminski, Fadaei, Erg{\"{u}}n, Okoh, Alaagib, Mudannayake,
  Alyafeai, Chien, Ruder, Guthikonda, Alghamdi, Gehrmann, Muennighoff, Bartolo,
  Kreutzer, {\"{U}}st{\"{u}}n, Fadaee, and Hooker]{ayacollection}
Shivalika Singh, Freddie Vargus, Daniel D'souza, B{\"{o}}rje Karlsson, Abinaya
  Mahendiran, Wei{-}Yin Ko, Herumb Shandilya, Jay Patel, Deividas Mataciunas,
  Laura O'Mahony, Mike Zhang, Ramith Hettiarachchi, Joseph Wilson, Marina
  Machado, Luisa~Souza Moura, Dominik Krzeminski, Hakimeh Fadaei, Irem
  Erg{\"{u}}n, Ifeoma Okoh, Aisha Alaagib, Oshan Mudannayake, Zaid Alyafeai,
  Minh~Vu Chien, Sebastian Ruder, Surya Guthikonda, Emad~A. Alghamdi, Sebastian
  Gehrmann, Niklas Muennighoff, Max Bartolo, Julia Kreutzer, Ahmet
  {\"{U}}st{\"{u}}n, Marzieh Fadaee, and Sara Hooker.
\newblock Aya dataset: An open-access collection for multilingual instruction
  tuning.
\newblock In Lun{-}Wei Ku, Andre Martins, and Vivek Srikumar (eds.),
  \emph{Proceedings of the 62nd Annual Meeting of the Association for
  Computational Linguistics (Volume 1: Long Papers), {ACL} 2024, Bangkok,
  Thailand, August 11-16, 2024}, pp.\  11521--11567. Association for
  Computational Linguistics, 2024.
\newblock \doi{10.18653/V1/2024.ACL-LONG.620}.
\newblock URL \url{https://doi.org/10.18653/v1/2024.acl-long.620}.

\bibitem[Smart(2025)]{multiwikiqa}
Dan~Saattrup Smart.
\newblock Multiwikiqa: A reading comprehension benchmark in 300+ languages,
  2025.
\newblock URL \url{https://arxiv.org/abs/2509.04111}.

\bibitem[Son et~al.(2025)Son, Hong, Ko, and Thorne]{mclm}
Guijin Son, Jiwoo Hong, Hyunwoo Ko, and James Thorne.
\newblock Linguistic generalizability of test-time scaling in mathematical
  reasoning.
\newblock In Wanxiang Che, Joyce Nabende, Ekaterina Shutova, and Mohammad~Taher
  Pilehvar (eds.), \emph{Proceedings of the 63rd Annual Meeting of the
  Association for Computational Linguistics (Volume 1: Long Papers)}, pp.\
  14333--14368, Vienna, Austria, July 2025. Association for Computational
  Linguistics.
\newblock ISBN 979-8-89176-251-0.
\newblock \doi{10.18653/v1/2025.acl-long.699}.
\newblock URL \url{https://aclanthology.org/2025.acl-long.699/}.

\bibitem[Stojanovski et~al.(2025)Stojanovski, Stanley, Sharratt, Jones,
  Adefioye, Kaddour, and
  K{\"{o}}pf]{stojanovski2025reasoninggymreasoningenvironments}
Zafir Stojanovski, Oliver Stanley, Joe Sharratt, Richard Jones, Abdulhakeem
  Adefioye, Jean Kaddour, and Andreas K{\"{o}}pf.
\newblock Reasoning gym: Reasoning environments for reinforcement learning with
  verifiable rewards.
\newblock In Danielle Belgrave, Cheng Zhang, Laura~N. Montoya, Hsuan{-}Tien
  Lin, Razvan Pascanu, Piotr Koniusz, Marzyeh Ghassemi, Nancy Chen, Iv{\'{a}}n
  Vladimir~Meza Ru{\'{\i}}z, and Arturo Loaiza{-}Bonilla (eds.), \emph{Advances
  in Neural Information Processing Systems 38: Annual Conference on Neural
  Information Processing Systems 2025, NeurIPS 2025, San Diego, CA, USA,
  December 2-7, 2025 / Mexico City, Mexico, November 30 - December 5, 2025},
  2025.
\newblock URL
  \url{http://papers.nips.cc/paper\_files/paper/2025/hash/528d56195a2c77c808494c86fa7c77ad-Abstract-Datasets\_and\_Benchmarks\_Track.html}.

\bibitem[Ta et~al.(2026)Ta, Nguyen, Nguyen, Wang, and
  Nakov]{ta2026turnregretregretbasedmultiturn}
Minh~Ngoc Ta, My~Anh~Tran Nguyen, Duong~D. Nguyen, Yuxia Wang, and Preslav
  Nakov.
\newblock One more turn, less regret: A regret-based multi-turn benchmark for
  llms' clarification policies, 2026.
\newblock URL \url{https://arxiv.org/abs/2607.21143}.

\bibitem[Taguchi \& Chiang(2024)Taguchi and
  Chiang]{taguchi2024languagecomplexityspeechrecognition}
Chihiro Taguchi and David Chiang.
\newblock Language complexity and speech recognition accuracy: Orthographic
  complexity hurts, phonological complexity doesn't.
\newblock In Lun{-}Wei Ku, Andre Martins, and Vivek Srikumar (eds.),
  \emph{Proceedings of the 62nd Annual Meeting of the Association for
  Computational Linguistics (Volume 1: Long Papers), {ACL} 2024, Bangkok,
  Thailand, August 11-16, 2024}, pp.\  15493--15503. Association for
  Computational Linguistics, 2024.
\newblock \doi{10.18653/V1/2024.ACL-LONG.827}.
\newblock URL \url{https://doi.org/10.18653/v1/2024.acl-long.827}.

\bibitem[Team et~al.(2026)Team, Bai, Bao,
  et~al.]{kimiteam2026kimik2openagentic}
Kimi Team, Yifan Bai, Yiping Bao, et~al.
\newblock Kimi k2: Open agentic intelligence, 2026.
\newblock URL \url{https://arxiv.org/abs/2507.20534}.

\bibitem[Team et~al.(2022)Team, Costa-jussà, Cross, Çelebi, Elbayad,
  Heafield, Heffernan, Kalbassi, Lam, Licht, Maillard, Sun, Wang, Wenzek,
  Youngblood, Akula, Barrault, Gonzalez, Hansanti, Hoffman, Jarrett, Sadagopan,
  Rowe, Spruit, Tran, Andrews, Ayan, Bhosale, Edunov, Fan, Gao, Goswami,
  Guzmán, Koehn, Mourachko, Ropers, Saleem, Schwenk, and Wang]{flores200}
NLLB Team, Marta~R. Costa-jussà, James Cross, Onur Çelebi, Maha Elbayad,
  Kenneth Heafield, Kevin Heffernan, Elahe Kalbassi, Janice Lam, Daniel Licht,
  Jean Maillard, Anna Sun, Skyler Wang, Guillaume Wenzek, Al~Youngblood, Bapi
  Akula, Loic Barrault, Gabriel~Mejia Gonzalez, Prangthip Hansanti, John
  Hoffman, Semarley Jarrett, Kaushik~Ram Sadagopan, Dirk Rowe, Shannon Spruit,
  Chau Tran, Pierre Andrews, Necip~Fazil Ayan, Shruti Bhosale, Sergey Edunov,
  Angela Fan, Cynthia Gao, Vedanuj Goswami, Francisco Guzmán, Philipp Koehn,
  Alexandre Mourachko, Christophe Ropers, Safiyyah Saleem, Holger Schwenk, and
  Jeff Wang.
\newblock No language left behind: Scaling human-centered machine translation,
  2022.
\newblock URL \url{https://arxiv.org/abs/2207.04672}.

\bibitem[{Tencent}(2026)]{tencent2026hy3}
{Tencent}.
\newblock Hy3 preview.
\newblock Model card, OpenRouter, 2026.
\newblock URL \url{https://openrouter.ai/tencent/hy3-preview}.
\newblock Released 2026-04-22; accessed 2026-09-02.

\bibitem[Uzan \& Pinter(2026)Uzan and
  Pinter]{uzan2026charbenchevaluatingroletokenization}
Omri Uzan and Yuval Pinter.
\newblock Charbench: Evaluating the role of tokenization in character-level
  tasks.
\newblock In Sven Koenig, Chad Jenkins, and Matthew~E. Taylor (eds.),
  \emph{Fortieth {AAAI} Conference on Artificial Intelligence, Thirty-Eighth
  Conference on Innovative Applications of Artificial Intelligence, Sixteenth
  Symposium on Educational Advances in Artificial Intelligence, {AAAI} 2026,
  Singapore, January 20-27, 2026}, pp.\  33296--33304. {AAAI} Press, 2026.
\newblock \doi{10.1609/AAAI.V40I39.40615}.
\newblock URL \url{https://doi.org/10.1609/aaai.v40i39.40615}.

\bibitem[Wang et~al.(2025)Wang, Zhang, Tang, Wei, Yang, Wang, Sun, Sun, Zhang,
  Wu, Cang, Zhang, Huang, Lin, Huang, and Zhou]{polymath}
Yiming Wang, Pei Zhang, Jialong Tang, Hao{-}Ran Wei, Baosong Yang, Rui Wang,
  Chenshu Sun, Feitong Sun, Jiran Zhang, Junxuan Wu, Qiqian Cang, Yichang
  Zhang, Fei Huang, Junyang Lin, Fei Huang, and Jingren Zhou.
\newblock Polymath: Evaluating mathematical reasoning in multilingual contexts.
\newblock In Danielle Belgrave, Cheng Zhang, Laura~N. Montoya, Hsuan{-}Tien
  Lin, Razvan Pascanu, Piotr Koniusz, Marzyeh Ghassemi, Nancy Chen, Iv{\'{a}}n
  Vladimir~Meza Ru{\'{\i}}z, and Arturo Loaiza{-}Bonilla (eds.), \emph{Advances
  in Neural Information Processing Systems 38: Annual Conference on Neural
  Information Processing Systems 2025, NeurIPS 2025, San Diego, CA, USA,
  December 2-7, 2025 / Mexico City, Mexico, November 30 - December 5, 2025},
  2025.
\newblock URL
  \url{http://papers.nips.cc/paper\_files/paper/2025/hash/3d5aa9a7ce28cdc710fbd044fd3610f3-Abstract-Datasets\_and\_Benchmarks\_Track.html}.

\bibitem[White et~al.(2025)White, Dooley, Roberts, Pal, Feuer, Jain,
  Shwartz{-}Ziv, Jain, Saifullah, Dey, Shubh{-}Agrawal, Sandha, Naidu, Hegde,
  LeCun, Goldstein, Neiswanger, and
  Goldblum]{white2025livebenchchallengingcontaminationlimitedllm}
Colin White, Samuel Dooley, Manley Roberts, Arka Pal, Benjamin Feuer,
  Siddhartha Jain, Ravid Shwartz{-}Ziv, Neel Jain, Khalid Saifullah, Sreemanti
  Dey, Shubh{-}Agrawal, Sandeep~Singh Sandha, Siddartha~V. Naidu, Chinmay
  Hegde, Yann LeCun, Tom Goldstein, Willie Neiswanger, and Micah Goldblum.
\newblock Livebench: {A} challenging, contamination-limited {LLM} benchmark.
\newblock In \emph{The Thirteenth International Conference on Learning
  Representations, {ICLR} 2025, Singapore, April 24-28, 2025}. OpenReview.net,
  2025.
\newblock URL \url{https://openreview.net/forum?id=sKYHBTAxVa}.

\bibitem[Wu et~al.(2026)Wu, Wen, Huang, Pang, Qiao, Sun, and Wang]{veritas}
Juntao Wu, Wei Wen, Xianting Huang, Shuai Pang, Ruizhi Qiao, Xing Sun, and
  Ke~Wang.
\newblock Breaking the evaluation paradox: Evaluating high-entropy search with
  computationally irreducible constraints.
\newblock In Maria Liakata, Viviane~P. Moreira, Jiajun Zhang, and David Jurgens
  (eds.), \emph{Findings of the {A}ssociation for {C}omputational
  {L}inguistics: {ACL} 2026}, pp.\  28209--28218, San Diego, California, United
  States, July 2026. Association for Computational Linguistics.
\newblock ISBN 979-8-89176-395-1.
\newblock \doi{10.18653/v1/2026.findings-acl.1406}.
\newblock URL \url{https://aclanthology.org/2026.findings-acl.1406/}.

\bibitem[Xie et~al.(2025)Xie, Huang, Zhang, Yu, Chen, Lin, Li, Ghazi, and
  Kumar]{xie2025memorizationlargelanguagemodels}
Chulin Xie, Yangsibo Huang, Chiyuan Zhang, Da~Yu, Xinyun Chen, Bill~Yuchen Lin,
  Bo~Li, Badih Ghazi, and Ravi Kumar.
\newblock On memorization of large language models in logical reasoning.
\newblock In Kentaro Inui, Sakriani Sakti, Haofen Wang, Derek~F. Wong, Pushpak
  Bhattacharyya, Biplab Banerjee, Asif Ekbal, Tanmoy Chakraborty, and
  Dhirendra~Pratap Singh (eds.), \emph{Proceedings of the 14th International
  Joint Conference on Natural Language Processing and the 4th Conference of the
  Asia-Pacific Chapter of the Association for Computational Linguistics,
  {IJCNLP-AACL} 2025, Mumbai, India, December 20-24, 2025}, pp.\  2742--2785.
  The Asian Federation of Natural Language Processing and The Association for
  Computational Linguistics, 2025.
\newblock \doi{10.18653/V1/2025.IJCNLP-LONG.148}.
\newblock URL \url{https://doi.org/10.18653/v1/2025.ijcnlp-long.148}.

\bibitem[Xie et~al.(2026)Xie, Liu, Yang, Yuan, Yang, Gao, and Wu]{mparbench}
Si'an Xie, Jiaxun Liu, Biao Yang, Wei Yuan, Fan Yang, Tingting Gao, and Ming
  Wu.
\newblock From reasoning depth to reasoning breadth: Evaluating multi-point
  associative reasoning in large language models, 2026.
\newblock URL \url{https://arxiv.org/abs/2608.10444}.

\bibitem[Xuan et~al.(2025)Xuan, Yang, Qi, Zeng, Xiao, Feng, Liu, Xing, Wang,
  Gao, Lu, Jiang, Li, Li, Yu, Dong, Gu, Li, Xie, Juefei{-}Xu, Khomh, Yoshie,
  Chen, Teodoro, Liu, Goebel, Ma, Marrese{-}Taylor, Lu, Iwasawa, Matsuo, and
  Li]{mmluprox}
Weihao Xuan, Rui Yang, Heli Qi, Qingcheng Zeng, Yunze Xiao, Aosong Feng, Dairui
  Liu, Yun Xing, Junjue Wang, Fan Gao, Jinghui Lu, Yuang Jiang, Huitao Li, Xin
  Li, Kunyu Yu, Ruihai Dong, Shangding Gu, Yuekang Li, Xiaofei Xie, Felix
  Juefei{-}Xu, Foutse Khomh, Osamu Yoshie, Qingyu Chen, Douglas Teodoro, Nan
  Liu, Randy Goebel, Lei Ma, Edison Marrese{-}Taylor, Shijian Lu, Yusuke
  Iwasawa, Yutaka Matsuo, and Irene Li.
\newblock Mmlu-prox: {A} multilingual benchmark for advanced large language
  model evaluation.
\newblock In Christos Christodoulopoulos, Tanmoy Chakraborty, Carolyn Rose, and
  Violet Peng (eds.), \emph{Proceedings of the 2025 Conference on Empirical
  Methods in Natural Language Processing, {EMNLP} 2025, Suzhou, China, November
  4-9, 2025}, pp.\  1513--1532. Association for Computational Linguistics,
  2025.
\newblock \doi{10.18653/V1/2025.EMNLP-MAIN.79}.
\newblock URL \url{https://doi.org/10.18653/v1/2025.emnlp-main.79}.

\bibitem[Yang et~al.(2025)Yang, Li, Yang, Zhang, Hui, Zheng, Yu, Gao, Huang,
  Lv, Zheng, Liu, Zhou, Huang, Hu, Ge, Wei, Lin, Tang, Yang, Tu, Zhang, Yang,
  Yang, Zhou, Zhou, Lin, Dang, Bao, Yang, Yu, Deng, Li, Xue, Li, Zhang, Wang,
  Zhu, Men, Gao, Liu, Luo, Li, Tang, Yin, Ren, Wang, Zhang, Ren, Fan, Su,
  Zhang, Zhang, Wan, Liu, Wang, Cui, Zhang, Zhou, and
  Qiu]{yang2025qwen3technicalreport}
An~Yang, Anfeng Li, Baosong Yang, Beichen Zhang, Binyuan Hui, Bo~Zheng, Bowen
  Yu, Chang Gao, Chengen Huang, Chenxu Lv, Chujie Zheng, Dayiheng Liu, Fan
  Zhou, Fei Huang, Feng Hu, Hao Ge, Haoran Wei, Huan Lin, Jialong Tang, Jian
  Yang, Jianhong Tu, Jianwei Zhang, Jianxin Yang, Jiaxi Yang, Jing Zhou,
  Jingren Zhou, Junyang Lin, Kai Dang, Keqin Bao, Kexin Yang, Le~Yu, Lianghao
  Deng, Mei Li, Mingfeng Xue, Mingze Li, Pei Zhang, Peng Wang, Qin Zhu, Rui
  Men, Ruize Gao, Shixuan Liu, Shuang Luo, Tianhao Li, Tianyi Tang, Wenbiao
  Yin, Xingzhang Ren, Xinyu Wang, Xinyu Zhang, Xuancheng Ren, Yang Fan, Yang
  Su, Yichang Zhang, Yinger Zhang, Yu~Wan, Yuqiong Liu, Zekun Wang, Zeyu Cui,
  Zhenru Zhang, Zhipeng Zhou, and Zihan Qiu.
\newblock Qwen3 technical report, 2025.
\newblock URL \url{https://arxiv.org/abs/2505.09388}.

\bibitem[Yao et~al.(2025)Yao, Wang, Hsieh, Zhou, Zou, Cheng, Wang, and
  Viswanath]{yao2025spinbenchllmsplanstrategically}
Jianzhu Yao, Kevin Wang, Ryan Hsieh, Haisu Zhou, Tianqing Zou, Zerui Cheng,
  Zhangyang Wang, and Pramod Viswanath.
\newblock Spin-bench: How well do llms plan strategically and reason socially?,
  2025.
\newblock URL \url{https://arxiv.org/abs/2503.12349}.

\bibitem[Zhang(2026)]{zhang2026creditgroundtruthauditing}
Haiyue Zhang.
\newblock Credit without ground truth: Auditing step-level credit assignment in
  llm agents against executed replay, 2026.
\newblock URL \url{https://arxiv.org/abs/2608.19760}.

\bibitem[Zhang et~al.(2025)Zhang, Wang, Li, Ren, Zhu, and Naseem]{turnbench}
Yiran Zhang, Mo~Wang, Xiaoyang Li, Kaixuan Ren, Chencheng Zhu, and Usman
  Naseem.
\newblock Turnbench-ms: A benchmark for evaluating multi-turn, multi-step
  reasoning in large language models.
\newblock In \emph{Findings of the Association for Computational Linguistics:
  EMNLP 2025}, pp.\  19892–19924. Association for Computational Linguistics,
  2025.
\newblock \doi{10.18653/v1/2025.findings-emnlp.1084}.
\newblock URL \url{http://dx.doi.org/10.18653/v1/2025.findings-emnlp.1084}.

\bibitem[Zhao et~al.(2026{\natexlab{a}})Zhao, Wang, Huang, Lu, and
  Liu]{zhao2026tasetokenawarenessstructured}
Chenzhuo Zhao, Xinda Wang, Yue Huang, Junting Lu, and Ziqian Liu.
\newblock {TASE:} token awareness and structured evaluation for multilingual
  language models.
\newblock In Sven Koenig, Chad Jenkins, and Matthew~E. Taylor (eds.),
  \emph{Fortieth {AAAI} Conference on Artificial Intelligence, Thirty-Eighth
  Conference on Innovative Applications of Artificial Intelligence, Sixteenth
  Symposium on Educational Advances in Artificial Intelligence, {AAAI} 2026,
  Singapore, January 20-27, 2026}, pp.\  34915--34922. {AAAI} Press,
  2026{\natexlab{a}}.
\newblock \doi{10.1609/AAAI.V40I41.40795}.
\newblock URL \url{https://doi.org/10.1609/aaai.v40i41.40795}.

\bibitem[Zhao et~al.(2026{\natexlab{b}})Zhao, Liu, Altinger, Sch{\"{u}}tze, and
  Hedderich]{zhao2026evaluatingrobustnesslargelanguage}
Raoyuan Zhao, Yihong Liu, Lena Altinger, Hinrich Sch{\"{u}}tze, and Michael~A.
  Hedderich.
\newblock Evaluating robustness of large language models against multilingual
  typographical errors.
\newblock In Maria Liakata, Viviane~P. Moreira, Jiajun Zhang, and David Jurgens
  (eds.), \emph{Proceedings of the 64th Annual Meeting of the Association for
  Computational Linguistics (Volume 1: Long Papers), {ACL} 2026, San Diego,
  California, United States, July 2-7, 2026}, pp.\  16059--16078. Association
  for Computational Linguistics, 2026{\natexlab{b}}.
\newblock \doi{10.18653/V1/2026.ACL-LONG.729}.
\newblock URL \url{https://doi.org/10.18653/v1/2026.acl-long.729}.

\bibitem[Zhu et~al.(2024)Zhu, Chen, Wang, Gong, Yang, and
  Xie]{zhu2024dyvaldynamicevaluationlarge}
Kaijie Zhu, Jiaao Chen, Jindong Wang, Neil~Zhenqiang Gong, Diyi Yang, and Xing
  Xie.
\newblock Dyval: Dynamic evaluation of large language models for reasoning
  tasks.
\newblock In \emph{The Twelfth International Conference on Learning
  Representations, {ICLR} 2024, Vienna, Austria, May 7-11, 2024}.
  OpenReview.net, 2024.
\newblock URL \url{https://openreview.net/forum?id=gjfOL9z5Xr}.

\end{thebibliography}
\bibliographystyle{tmlr}

\appendix

\section{Extended related work}
\label{app:related}

Section~\ref{sec:related} discusses only the work the argument depends on. This
appendix is the survey, and it is also where the boundary of our second claim is
made auditable: every near miss we know of is listed, with the property that
separates it.

\subsection{Deduction and guessing games as LLM benchmarks}

Guessing and code-breaking games are a well-populated corner of LLM evaluation.
Dialogue games including Wordle are scored by
clembench~\citep{chalamalasetti2023clembenchusinggameplay,beyer2024clembench2024challengingdynamiccomplementary};
LMRL-Gym~\citep{abdulhai2023lmrlgymbenchmarksmultiturn} builds multi-turn RL tasks
around twenty questions and guessing;
TextArena~\citep{guertler2025textarena} and
Orak~\citep{park2025orakfoundationalbenchmarktraining} ship large collections of
games as environments;
MastermindEval~\citep{golde2025mastermindevalsimplescalablereasoning} isolates
deduction in Mastermind with a scalable difficulty knob;
Multi-Turn Puzzles~\citep{badola2025multiturnpuzzlesevaluatinginteractive}
evaluates interactive reasoning under partial information; Reasoning
Gym~\citep{stojanovski2025reasoninggymreasoningenvironments} supplies procedurally
generated reasoning environments with verifiable rewards. Two further benchmarks
share our resistance strategy rather than our task:
WILT~\citep{banatt2024wiltmultiturnmemorizationrobustinductive} is multi-turn and
memorisation-robust by construction, and
TCG-Bench~\citep{alrashed-etal-2026-cards} obtains contamination resistance from a
public engine with hidden cards, which is a stronger mechanism than ours,
a hidden secret, not a public generator.
FALSIFYBENCH~\citep{bertolazzi2026falsifybenchevaluatinginductivereasoning} scores
rule discovery, where the hypothesis space and not the answer set is what
narrows. On the same shelf, MTR-Bench~\citep{mtrbench} includes a
\emph{Password Breaker} task, and MPAR-Bench~\citep{mparbench} is a bilingual
implementation of \emph{Just One}. Neither returns positional
feedback and neither scores against an optimum.

What separates ours is the feedback signal. Every environment above
returns either a per-letter label (Wordle's green/yellow/grey), a per-position
label, or a natural-language response. Bulls and cows return two integers, and
the identities behind them are withheld. That is strictly less information per
turn, and it is why a reply is consistent with many secrets, not a few.

\textbf{The near-miss list, stated so the boundary can be checked.}
\emph{Jotto} is the word game whose feedback is a count of common letters, studied
formally by \citet{Beeler1971InformationTA} and
\citet{ganzfried2016computingstronggametheoreticstrategies}, but not published as
an LLM benchmark, and count-only feedback omits the positional component
entirely. \emph{TextArena's Mastermind variant} is Bulls \& Cows with duplicate
symbols disabled, played over digits instead of words, so it carries no lexicon
and no orthography. \emph{TurnBench-MS}~\citep{turnbench} is the closest published
benchmark in task shape (interactive code-breaking, hidden rules, sequential
guesses, structured feedback), and is scored on accuracy and average turns.
Neither of the first two is multilingual.

The distinction is aggregate counts against per-letter labels, and it is
the whole of the claim. Positional feedback alone would not separate us: Wordle
is a word-based code-breaking game with positional letter marks, and clembench,
LMRL-Gym and Multi-Turn Puzzles all ship it. What none of them returns is a bare
count with the identities withheld.

\subsection{Exact optima for code-breaking games}

Our denominator has a fifty-year lineage, and it is not ours.
\citet{zbMATH03559318} introduced worst-case-optimal Mastermind play, minimising the largest surviving partition. \citet{zbMATH00599564} and
\citet{zbMATH02148779} refined and independently confirmed the resulting bounds.
The policy we actually use as a ceiling is \citeauthor{Neuwirth_1982}'s
maximise-partition-entropy strategy~\citep{Neuwirth_1982},
measured on four-peg six-colour Mastermind by
\citet{DBLP:journals/icga/Kooi05}. \citet{bertsimas} solve Wordle exactly as a
finite-state Markov decision process, obtaining the dynamic-programming optimal
opening word for one fixed English list.

Two distinctions follow. First, \emph{minimax-optimal is not
expected-information-optimal}: Knuth minimises the
largest remaining partition and we maximise expected bits, so ``optimal Mastermind'' under the Knuth convention names a different quantity
from the one our ceiling reports. Second, \emph{our optimum is greedy}. It maximises expected information one
step ahead and does not minimise expected turns over the episode, which is the
harder object \citeauthor{bertsimas} compute offline for a single language and a
single word list. We call it the greedy optimum for that reason.
Computing the dynamic-programming optimum across \NCELLS{} cells is not feasible,
and the greedy policy's own \NEPSARM{}-episode solve rate of 97.0\%
(Section~\ref{sec:limitations}) bounds how much the distinction could matter here.

\subsection{Regret, information gain and per-step scoring}

Every ingredient of our measure exists in prior work. The conjunction, rather
than any ingredient, is what we claim, and each neighbour below is excluded by a
different clause of it.

\emph{Regret in bits against an exactly enumerated optimum} is reported by
\citet{ozelim2026measuringincontextalgorithmicreasoning}, over a passive
predictive distribution scored against a Bayes-optimal reference. There is no
agent, no action set and no episode, so the quantity is a property of a
distribution, not of a decision.

\emph{Per-episode regret in an LLM benchmark} is reported by
\citet{ta2026turnregretregretbasedmultiturn} for clarification policies, against a
reference policy that their own limitations describe as benchmark-relative rather
than an oracle measure. The aggregation matches ours, but the baseline does not.

\emph{Per-step scoring against an exact solver} is done by
SPIN-Bench~\citep{yao2025spinbenchllmsplanstrategically}, which compares LLM moves
to minimax and Stockfish in perfect-information games. This is the closest
per-action-against-a-computed-optimum precedent we found. It is not
information-theoretic: no bits, no regret, and no partial observability.

\emph{Expected information gain per action, against an exact optimum over an
enumerable set}, is the cognitive-science
lineage~\citep{Ruggeri_2016,Meder_2019,Nelson_2014}, which measures how efficiently
children and adults search. It is computed as a per-question mean, never summed
over an episode and never called regret.

\emph{Argmax over the model's own sampled candidates} is what
\citet{grand2024looselipssinkships,grand2025shootfirstaskquestions} compute for
question-asking agents. This is a different object from an argmax over the full
legal action set: it measures whether a model chose well among the options it
generated, not whether those options were the right ones to consider.

\citet{bertolazzi-etal-2023-chatgpts} is the direct antecedent of our result
rather than of our measure, reporting expected information gain for ChatGPT in
twenty questions and finding it far from optimal and below their baseline.

\subsection{Multilingual benchmark scale and provenance}

\textbf{Scale, stated against the full field.} Global
PIQA~\citep{chang2025globalpiqaevaluatingcommonsense} covers 141 language
varieties with native-speaker construction throughout, and
INCLUDE~\citep{romanou2024includeevaluatingmultilinguallanguage} covers 44 from
regional examinations. Seven general-purpose multilingual benchmarks exceed \NCONFIGS{} outright, and naming them is the form the claim has to take: MultiWikiQA~\citep{multiwikiqa} at
306 languages, though LLM-generated and fluency-validated in only 30 of them;
FLORES-200~\citep{flores200} at 200; Global PIQA at 141;
Belebele~\citep{belebele} at 122 language variants; the Aya
Collection~\citep{ayacollection} at 114; XTREME-UP~\citep{xtremeup} at 88; and
MEGAVERSE~\citep{megaverse} at 83, whose count is a union over constituent
benchmarks rather than independent coverage. In the reasoning band specifically,
MuBench~\citep{mubench} reaches 61, MCLM~\citep{mclm} 55,
INCLUDE~\citep{romanou2024includeevaluatingmultilinguallanguage} 44,
MMLU-ProX~\citep{mmluprox} 29 and
PolyMath~\citep{polymath} 18, which
PluraMath~\citep{pluramath} extends to 36 by adding 18 lower-resourced
languages.

The same holds by writing system, which is why Section~\ref{sec:related} claims
script \emph{types}, not a script count. Global PIQA reports 24 scripts
against our 22, and GlotOCR
Bench~\citep{kargaran2026glotocrbenchocrmodels} exceeds every benchmark here at
over 100, though it scores optical character recognition rather than reasoning. A count places us mid-table. What does not appear elsewhere is a scoring
function that changes with the script type.

The surviving claim is narrower and holds. Among multilingual benchmarks built on
\emph{deductive games}, the previous maximum is 14 languages in the Multilingual
Reasoning Gym~\citep{dobler2026multilingualreasoninggymmultilingual}, followed by
MultiZebraLogic~\citep{bruun2025multizebralogicmultilinguallogicalreasoning} at
nine, the abstract-reasoning games of
\citet{guerrasolano2025thinkgloballygrouplocally} at five, and
MultiNRC~\citep{multinrc} at three.
LINGOLY~\citep{bean2024lingolybenchmarkolympiadlevellinguistic} is the
instructive non-comparison: it poses olympiad linguistics puzzles \emph{about}
many low-resource languages while evaluating in English, so its language count
measures subject matter rather than evaluation coverage.

How items are produced matters as much as how many there are.
\citet{kreutzer-etal-2022-quality} audit web-crawled multilingual corpora and find
systematic quality failures in lower-resourced languages, and
\citet{ploeger2024typologicaldiversitynlp} show that ``typologically diverse'' is
claimed far more often than it is substantiated. Our items are generated from a
lexicon instead of translated or written, which avoids translationese but inherits whatever the source corpora encode. The
provenance asymmetry this leaves in 29 configurations is described in
Appendix~\ref{app:corpus}.

\subsection{Characters, graphemes and tokenization}

The orthographic result in Section~\ref{sec:orthography} sits in an active line.
EXECUTE~\citep{edman2025executemultilingualbenchmarkllm} tests character-level
understanding across languages and finds non-Latin scripts, Hindi among them, markedly harder. Our abugida dissociation extends that
finding to 13 abugidas and
shows what it degrades downstream.
CharBench~\citep{uzan2026charbenchevaluatingroletokenization} isolates
tokenization's role in character-level tasks.
SCRIPT~\citep{kim2026scriptsubcharactercompositionalrepresentation} and
TASE~\citep{zhao2026tasetokenawarenessstructured} address Korean sub-character
structure directly, which is why Section~\ref{sec:env} claims only the unit
\emph{control}, not the observation that jamo-level structure matters.
\citet{petrov2023languagemodeltokenizersintroduce} document the unequal token
cost of non-Latin scripts.

The distinction that keeps our contribution here narrow.
MulTypo~\citep{zhao2026evaluatingrobustnesslargelanguage} measures downstream
damage from character errors, but \emph{injects} them. What is unclaimed
elsewhere is \emph{model-emitted} grapheme errors carrying an \emph{in-episode}
penalty: a malformed guess in our environment wastes a turn and the information that
turn would have yielded, without any perturbation being applied.

For the two observations we report and do not explain (Thai's malformed rate,
Armenian's) two hypotheses exist in the literature and we pursue neither:
grapheme-inventory size and orthographic depth as predictors of error
rate~\citep{taguchi2024languagecomplexityspeechrecognition}, and tokenizer
boundaries interacting with reasoning~\citep{ayoobi2026saythistokenizerbetrays}.

\subsection{Difficulty axes and contamination}

The search-space difficulty axis belongs to prior work. ZebraLogic~\citep{lin2025zebralogicscalinglimitsllms} scales logic puzzles by
search-space size and reports a ``curse of complexity'' (accuracy collapsing as
the space grows), and DyVal~\citep{zhu2024dyvaldynamicevaluationlarge},
NPHardEval~\citep{fan2024nphardevaldynamicbenchmarkreasoning} and
VERITAS~\citep{veritas} generate difficulty dynamically. That axis is occupied. What we add is that our axis is denominated in
\emph{bits}, which are commensurable across alphabets of very different size in a
way a raw candidate count is not, and that the greedy optimum remains computable at
every setting, so we report distance from it, not accuracy.
ZebraLogic's scaling result also predicts our abugida collapse, and an axis that
reproduces a known scaling law is measuring something real.

On contamination the defensible claim is narrow. LiveBench~\citep{white2025livebenchchallengingcontaminationlimitedllm} describes
itself as contamination-\emph{limited}, having found the stronger claim
untenable, and \citet{xie2025memorizationlargelanguagemodels} show that
procedurally generated logical-reasoning problems are memorised regardless.
Section~\ref{sec:env} therefore argues from the instance space rather than
asserting resistance.

\subsection{Statistical practice in multilingual evaluation}

Section~\ref{sec:stats} follows established practice instead of inventing any.
\citet{miller2024} is the direct source for clustered standard errors on grouped
eval items and for paired differences as a variance reduction.
\citet{abadie2023} establish that clustering is a design question settled by where
sampling occurred, which is what resolves the axis disagreement noted in
Section~\ref{sec:stats}. \citet{riezler2005} show permutation $p$-values to be
conservative where bootstrap $p$-values are anti-conservative on corpus-level
ratio metrics. \citet{dror-etal-2018-hitchhikers,dror-etal-2017-replicability}
give the protocol for choosing a test from a metric's properties and for
replicability across datasets.

Treating languages as a fixed effect is a documented error with a long history:
\citet{Clark_1973} named it in psycholinguistics, and
\citet{ball2024countllmsfixedeffectfallacy} show the field re-committing it in LLM
capability claims. \citet{mielke2020kindlanguagehardlanguagemodel} and
\citet{Jaeger_2011} supply the mixed-effects treatment of areal and genetic
dependence between languages.
\citet{heineman2025} recommend continuous metrics over binary ones for
differentiating models, which is independent support for ranking by decision
quality and not by OPR, and \citet{kotawala2026} finds a substantial fraction
of public leaderboard pairs statistically unresolved.

Aggregation is a choice, and we state ours. A single $\eta$ pooled over
\NCONFIGS{} configurations weights every configuration equally, and that is an
aggregation choice, not a neutral default.
\citet{kreutzer2025dejavumultilingualllm} make the general case that
multilingual generative evaluation lacks the reporting standards machine
translation developed, aggregation among
them. Weighting by speaker population, by resource level or by script family would give
different numbers from the same episodes. We report per-configuration results in
Appendix~\ref{app:perlang} so that any such reweighting can be computed from what
we publish, but the headline figures are unweighted means and should be read as
such.

\section{Corpus construction}
\label{app:corpus}
\textbf{Sources.} Two corpora with two distinct jobs, joined on the
orthography's canonical form and never on raw surface strings.
kaikki.org, a wiktextract dump of Wiktionary, decides lexical validity:
open-class lemma, excluding proper nouns and inflected forms.
hermitdave/FrequencyWords, over OpenSubtitles 2018, decides
rankability, supplying the Zipf value that orders a cell and gates line~1 of
Algorithm~\ref{alg:answerset}.

\textbf{Why \texttt{wordfreq} is not used}, since it is the obvious choice. Its
\texttt{small} lists floor at Zipf 3.0, which truncated 12 of 23 pilot
dictionaries at exactly that value, a sourcing artefact that would have read
as a linguistic result. It also merges Croatian, Serbian and Bosnian into one
transliterated code, which would destroy the Serbian script control.

\textbf{Provenance.} Twenty-nine of the \NCONFIGS{} configurations are ranked from
Leipzig Wikipedia corpora instead of subtitles, mostly because no usable subtitle
corpus exists for them. Their frequency estimates are therefore not strictly
comparable with the rest. Excluding all 29 does not change the result: every arm
stays below random-consistent.
Separately, OpenSubtitles is dialogue register throughout, so colloquial vocabulary is over-represented in every
language ranked from it.

\textbf{Reproducibility.} A lock file pins every input artifact by SHA-256, and
the frozen per-cell pools are shipped with the environment, so a cell is
reconstructible without re-running the extraction. Part-of-speech and proper-noun
filters, per-language candidate caps, and the corpus defects found by trace
analysis and corrected before the freeze are documented alongside it.
\section{Per-language and per-cell results}
\label{app:perlang}
\begin{figure}[p]
\begin{center}
\includegraphics[width=0.86\linewidth]{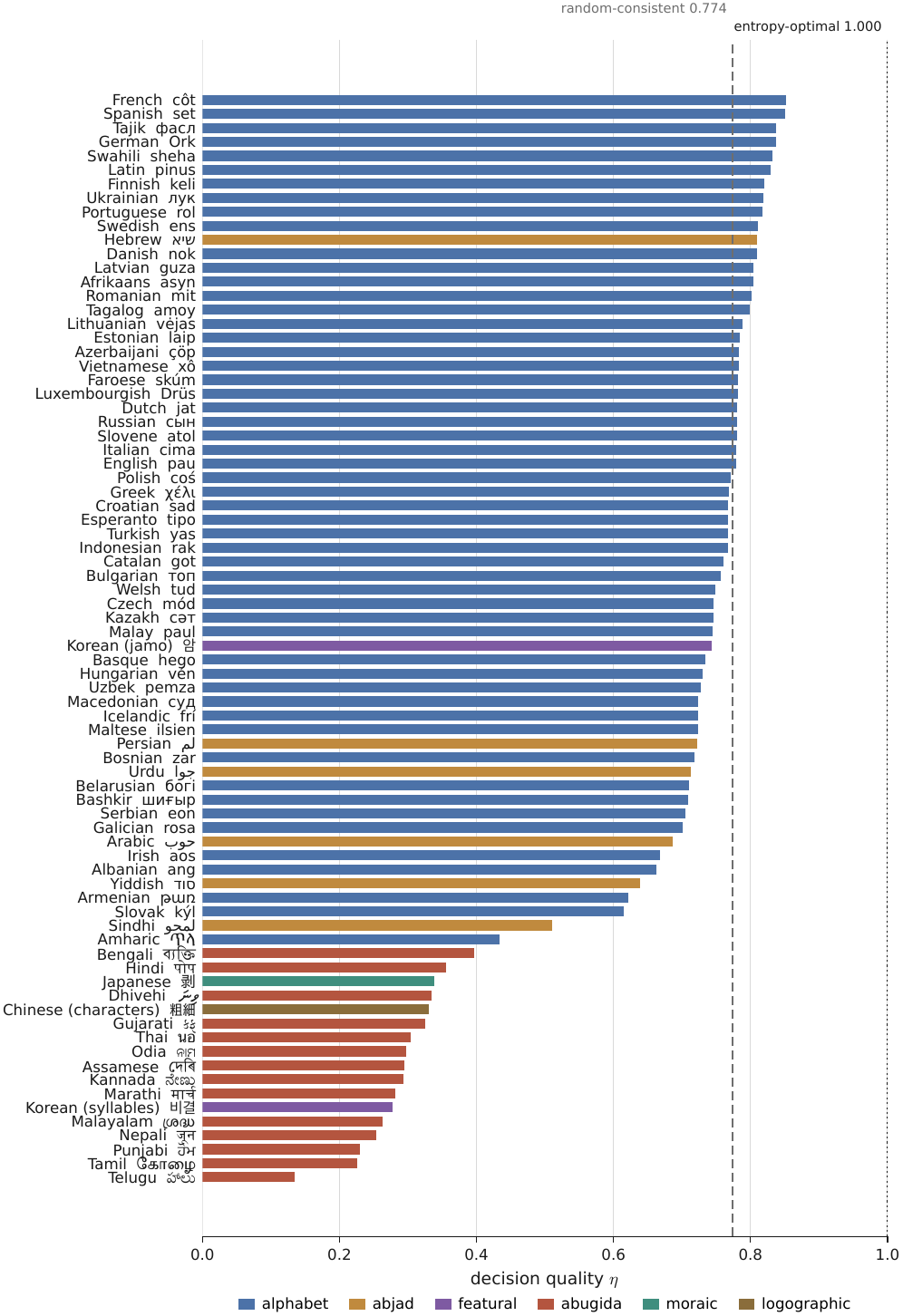}
\end{center}
\caption{\textbf{Language matters more than model.} One bar per playable
configuration for gpt-5.5, sorted by decision quality $\eta$ and coloured by
script family,
against the two reference policies. 51 of the \NCONFIGS{} configurations fall
below random-consistent. The spread runs from French 0.852 to Telugu 0.135,
wider than the entire gap between the best and worst model on the frozen mix,
which is the reason the benchmark is multilingual rather than a
single-language deduction test. Labels give each language's name beside a word
in its own script.}
\label{fig:bylang}
\end{figure}

\begin{figure}[t]
\begin{center}
\includegraphics[width=0.82\linewidth]{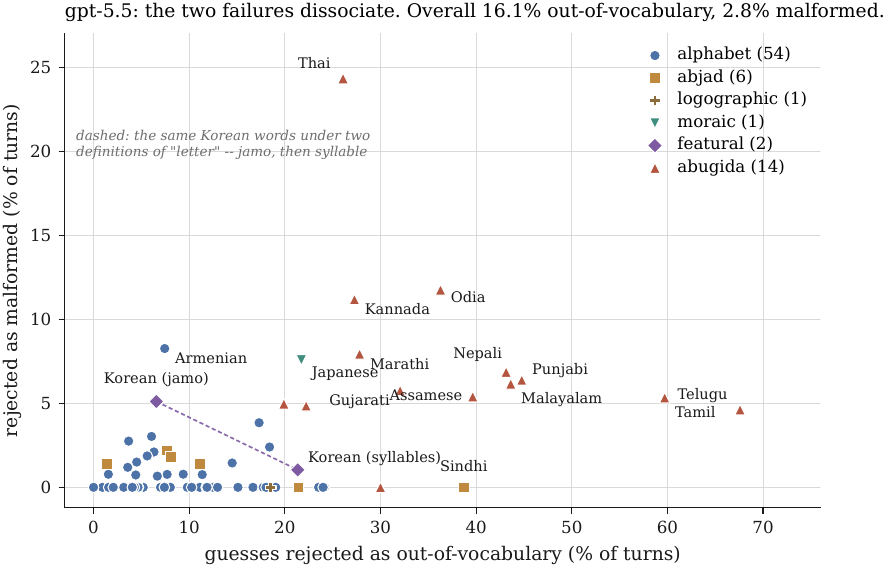}
\end{center}
\caption{\textbf{Lexical access and grapheme handling dissociate.} One point
per configuration for gpt-5.5: out-of-vocabulary rate against malformed rate,
coloured by script family, outliers labelled. Abugidas run to extreme
out-of-vocabulary rates (Telugu 67.6\%, Tamil 59.7\%) while their malformed rates stay bounded: the model segments the script and does not know
the words. Sindhi, an abjad, shows the same shape at 38.7\% out-of-vocabulary and
0.0\% malformed. Thai is alone on the other axis at 24.3\% malformed, three
times any other configuration. The dashed segment joins the two Korean
entries: the same words trade format failures for vocabulary failures almost
one-for-one when the unit of the task changes. Abugidas are elevated on
\emph{both} axes relative to alphabets, and the two rates are not proportional,
though neither is the abugida malformed rate itself low.}
\label{fig:oov}
\end{figure}

\begin{figure}[t]
\begin{center}
\includegraphics[width=0.94\linewidth]{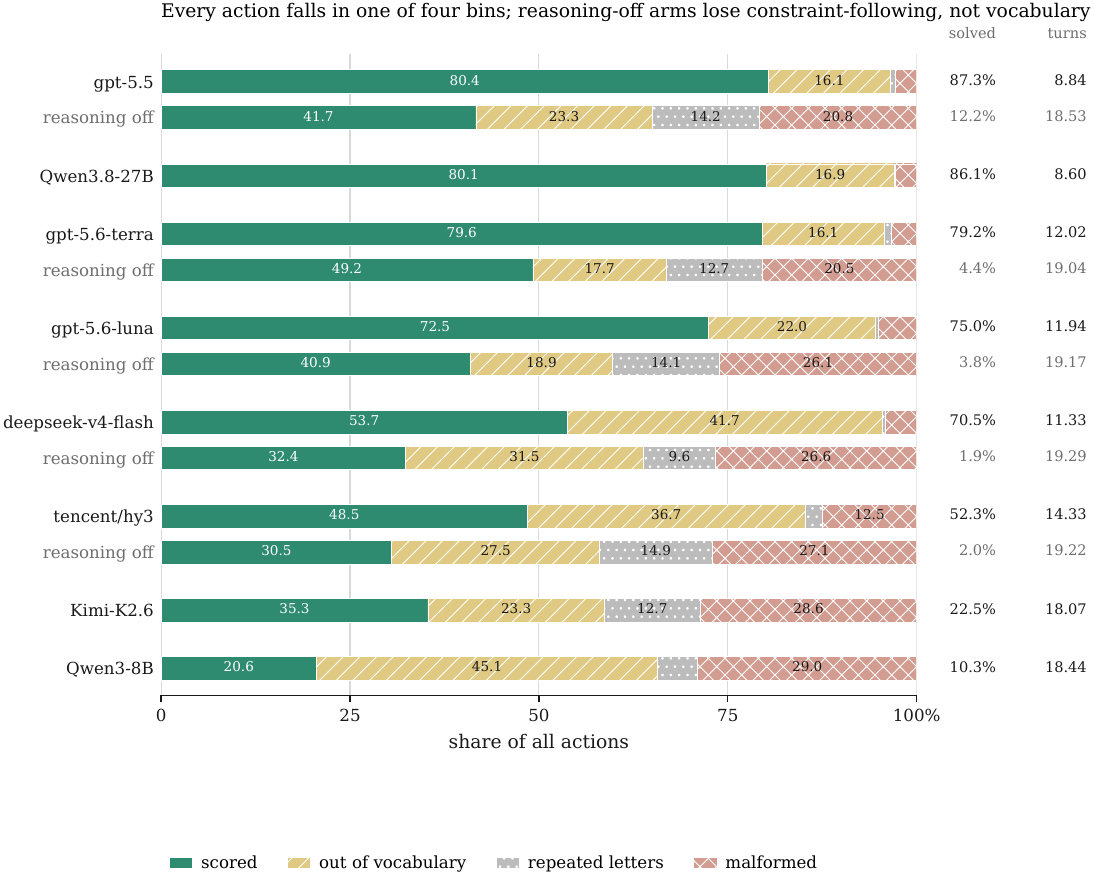}
\end{center}
\caption{\textbf{Every action falls into exactly one bin.} Composition of all
actions per arm, with each model's reasoning-off arm directly beneath its
reasoning-on arm. \emph{Lexical access is orthogonal to constraint following}: tencent/hy3 reaches 48.5\% scored actions
with 36.7\% out-of-vocabulary while its repeated-letter rate stays near
gpt-5.5's. \emph{Reasoning improves constraint compliance, not vocabulary}:
turning it off moves repeated-letter violations from 0.4--2.3\% to 9.6--15.1\%
and malformed from 2.8--12.5\% to 20.5--33.7\%, while out-of-vocabulary barely
shifts. Two models admit no matched reasoning-off arm and therefore have no
partner row.}
\label{fig:bins}
\end{figure}

The figures in this section give per-configuration and per-cell results for
\BESTMODEL{}: decision quality by configuration (Figure~\ref{fig:bylang}) and the
two failure rates that separate lexical from graphemic competence
(Figure~\ref{fig:oov}). Figure~\ref{fig:bins} gives the four-bin composition for
every arm. The machine-readable per-cell table ($\eta$, OPR@1bit
and the four bins for every arm, configuration and word length) ships with the
released environment, since it is too large to print and is more useful as data
than as a page of numbers.

\textbf{Tokenisation.} The GPT-5 tokenizers are not public, so we used the public
o200k tokenizer as a proxy. Over the answer sets, a letter costs about $0.4$
tokens in Latin-script languages and $2$ to $4$ in Odia, Amharic and Dhivehi, and
tokens per letter correlates with lower decision quality across the \NCONFIGS{}
configurations (Spearman $\rho = -0.73$). Script family and the amount of training
text per language vary together with it, so this correlation does not isolate the
tokenizer. The Korean pair does: the same words, written as the same Hangul
strings and therefore tokenized identically, score $\eta = 0.75$ when letters are
counted as jamo and $0.28$ when they are counted as syllable blocks. What the
model has to count matters more than how the word is tokenized.

\section{The reasoning control}
\label{app:reasoning}\label{sec:reasoning}
This is a control, not a finding: that reasoning helps is not in question. Its
job is to establish that the arms compared in Table~\ref{tab:ladder} are compared
at matched inference budgets, since a table drawn from single arms is exactly the
unmatched-budget comparison \citet{mcfadyen2026inferencecomputeshapesfrontier}
warn against.

Table~\ref{tab:factorial} gives the \NFACTORIAL{} models with both arms, paired
within model on shared cells and clustered on language. Effects run $+0.31$ to
$+0.51$ in decision quality and every interval excludes zero. Each is
larger than the entire spread between models at matched reasoning
($0.462$--$0.641$): a comparison drawn from single arms would measure the
reasoning parameter and not the models.
Differences are reported instead of ratios, since a ratio over a small
denominator varies for reasons unrelated to the effect.

The control also has a finding inside it. Two of the \NMODELS{} models have no matched pair: one vendor does not honour a
reasoning-effort parameter at all, and the self-hosted arm was run before the
parameter was set. Matched inference budgets are not always obtainable, and a
protocol that assumes they are will compare arms that are not comparable without
saying so.
\begin{table}[t]
\caption{\textbf{Model $\times$ reasoning, paired within model on shared cells}, clustered
on language, $10^4$ permutations. The reasoning-off column is restricted to the
cells its reasoning-on partner covers, so each row is a like-for-like contrast.}
\label{tab:factorial}
\begin{center}
\small
\setlength{\tabcolsep}{4pt}
\begin{tabular}{llrrrrrrrr}
\toprule
 & & & shared & & \multicolumn{2}{c}{$\eta$} & & & \\
\cmidrule(lr){6-7}
model & vendor & seeds & eps. & langs & off & on & $\Delta\eta$ & 95\% CI & $p$ \\
\midrule
deepseek-v4-flash & DeepSeek & 3 & 851 & 78 & 0.112 & 0.538 & +0.425 & [+0.387, +0.460] & $<$0.001 \\
gpt-5.5 & OpenAI & 3 & 915 & 78 & 0.235 & 0.641 & +0.406 & [+0.359, +0.451] & $<$0.001 \\
gpt-5.6-luna & OpenAI & 3 & 915 & 78 & 0.189 & 0.578 & +0.389 & [+0.345, +0.431] & $<$0.001 \\
gpt-5.6-terra & OpenAI & 3 & 915 & 78 & 0.216 & 0.590 & +0.373 & [+0.331, +0.412] & $<$0.001 \\
tencent/hy3-preview & Tencent & 1 & 300 & 78 & 0.127 & 0.462 & +0.335 & [+0.299, +0.370] & $<$0.001 \\
\bottomrule
\end{tabular}
\end{center}
\end{table}

\section{Prompt sensitivity}
\label{app:scaffold}\label{sec:scaffold}

The gap in Section~\ref{sec:spine} could be a property of our prompt rather than
of the models, so we tested it directly. Paired arms play identical cells, seeds
and secrets and differ only in a reply instruction that spells out the deduction
procedure: restate what each reply rules in or out, track the letters known in
and out, check the next guess against them, and prefer a guess that splits the
remaining candidates (Appendix~\ref{app:prompts}).

\textbf{Coaching makes play worse.} The scaffolded arm takes 7.64 turns against
6.90 bare. It violates the stated constraints less often and converts that into
more turns, not fewer, and both arms remain below random-consistent. The
gap is not an artefact of the prompt. (Measured on a five-language subset.)

One published result runs the other way.
\citet{bertolazzi-etal-2023-chatgpts} report that a stepwise scaffold
\emph{helped} in twenty questions, 6.4 against 7.24 questions. The comparison is
not direct (a different game, an earlier model generation, and a scaffold that
names one failure of hypothesis-space updating where ours states the whole
strategy), but it is a counter-example to a load-bearing result, and scaffolding
effects are task- and generation-dependent.

\section{Prompts}
\label{app:prompts}
Every arm gets our system prompt, with three slots we fill per episode:
the language name, the word length, and the generating rule.

\begin{quote}\small\ttfamily\raggedright
You are playing Bulls and Cows with words, in \{language\}.\\[2pt]
I have chosen a secret word. Each turn you guess a word and I reply with:\\
\hspace*{2em}bulls = how many letters are correct AND in the correct position\\
\hspace*{2em}cows\ \ = how many letters are correct but in the WRONG position\\[2pt]
Rules of this game:\\
- The secret is exactly \{n\} letters long.\\
- Every letter of the secret is different; no letter repeats.\\
- \{rule\}\\
- Your guess must also be a \{n\}-letter \{language\} word with no repeated
letter, drawn from the same set. Guesses outside that set are rejected and cost
you a turn without giving information.\\
- Letters are counted in the \{language\} alphabet. \{alphabet\_note\}\\[2pt]
Reply with ONLY your next guess, as a single word, on one line. No explanation,
no punctuation, no quotes.
\end{quote}

The generating rule is disclosed, in the \texttt{rule} slot: the answer
set is the most frequent nouns of the language at that length with no repeated
letter. This reveals no word, but it makes the set reconstructible from the
model's own lexical knowledge, which is the capability under test. Without it, a
rejected guess could be blamed on a hidden vocabulary and not on the player.

\textbf{Hazard notes} fill \texttt{alphabet\_note} and state how the language's
digraphs, trigraphs or tone marks are counted, for Hungarian, that
\texttt{cs, dz, dzs, gy, ly, ny, sz, ty, zs} each count as one letter. 38 of the
\NCONFIGS{} configurations carry one. The note is an experimental condition
and not a setting: with it present the prompt teaches part of the capability
being measured, so it is recorded per episode in the trace.

\textbf{The scaffold arm} (Appendix~\ref{app:scaffold}) replaces only the reply
instruction, asking the model to restate what each past reply rules in or out,
list the letters known in and out, check its next guess against them, and prefer
a guess that splits the remaining possibilities, then to end with
\texttt{GUESS: <word>}. It states the strategy without performing any of it.
\section{Excluded episodes and seed counts}
\label{app:coverage}
Every reported arm attempted every cell. An episode that failed to complete is
excluded rather than retried or imputed. Table~\ref{tab:coverage} gives the
counts.

\begin{table}[h]
\caption{\textbf{Per-arm coverage.} Attempted episodes, episodes scored, and the
cause of each loss. Three arms lost nothing.}
\label{tab:coverage}
\begin{center}
\small
\begin{tabular}{llrrrl}
\toprule
arm & thinking & seeds & attempted & scored & losses \\
\midrule
gpt-5.5 & \texttt{medium} & 3 & 915 & 915 & --- \\
gpt-5.6-terra & \texttt{medium} & 3 & 915 & 915 & --- \\
gpt-5.6-luna & \texttt{medium} & 3 & 915 & 915 & --- \\
deepseek-v4-flash & \texttt{medium} & 3 & 914 & 852 & 56 content filter, 5 timeout, 1 other \\
tencent/hy3 & \texttt{medium} & 1 & 305 & 300 & 5 provider error \\
Kimi-K2.6 & --- & 3 & 915 & 879 & 36 content filter \\
\SMALLMODEL{} & --- & 1 & 305 & 271 & 34 context overrun \\
Qwen3.8-27B & \texttt{medium} & 1 & 305 & 108 & 126 budget, 44 truncated, 27 provider \\
\midrule
gpt-5.5 & \texttt{none} & 3 & 915 & 915 & --- \\
gpt-5.6-terra & \texttt{none} & 3 & 915 & 915 & --- \\
gpt-5.6-luna & \texttt{none} & 3 & 915 & 915 & --- \\
deepseek-v4-flash & \texttt{none} & 3 & 915 & 914 & 1 content filter \\
tencent/hy3 & \texttt{none} & 1 & 305 & 305 & --- \\
\bottomrule
\end{tabular}
\end{center}
\end{table}

Two causes account for almost all of it. \textbf{Content filters} returned an
empty completion with \texttt{finish\_reason = content\_filter} on 93 episodes across three arms. The filter fires on the response, not the
prompt, and the
episode cannot be continued. \textbf{Context overrun} accounts for all 34
\SMALLMODEL{} losses and is a harness interaction, not a model failure:
a turn that exhausts the generation cap returns no parsable guess, so the raw
output is recorded as the action and re-rendered in the next prompt, which
overflows the window (Appendix~\ref{app:harness}). \textbf{The generation budget}
accounts for Qwen3.8-27B at $35\%$ coverage. A model may deliberate
without bound and an evaluation may not, so every arm runs under a budget and an
episode exceeding it is dropped rather than waited out. That budget is a stated
condition of the measurement, identical for every arm.

The exclusion is not neutral. All three causes correlate with cell difficulty,
since harder cells produce longer deliberation and more unusual strings, so an
arm's decision quality is conditioned on the episodes that survived. The three
arms at full coverage are unaffected. Qwen3.8-27B carries by far the largest
loss, and its interval is correspondingly the widest in
Table~\ref{tab:ladder}.

\section{Metric selection}
\label{app:metric}

\begin{table}[t]
\caption{\textbf{Choosing $\varepsilon$.} Share of episodes below each candidate
threshold, reasoning-on arms on the frozen mix. Section~\ref{sec:opr} gives the
four requirements and why $\varepsilon = 1$ bit is the only threshold meeting
all of them.}
\label{tab:epsilon}
\begin{center}
\begin{tabular}{lrrrr}
\toprule
threshold & gpt-5.5 & gpt-5.6-terra & gpt-5.6-luna & tencent/hy3 \\
\midrule
regret $= 0$ \quad (OPR@0) & 0.0\% & 0.0\% & 0.0\% & 0.0\% \\
regret $\le 0.5$ bits & 2.1\% & 1.2\% & 1.5\% & 1.0\% \\
\textbf{regret $\le 1$ bit \quad (OPR@1bit)} & 9.9\% & 6.3\% & 6.3\% & 3.7\% \\
regret $\le 2$ bits & 36.5\% & 21.4\% & 24.3\% & 12.3\% \\
\bottomrule
\end{tabular}
\end{center}
\end{table}

\begin{table}[h]
\caption{\textbf{Why decision quality $\eta$ ranks and OPR does not.} \emph{Upper:} marginal 95\% intervals,
language-clustered bootstrap, $10^4$ replicates. \emph{Lower:} the same two
comparisons run paired on shared episodes. Discussed in
Section~\ref{sec:no-opr-ranking}.}
\label{tab:stability}
\begin{center}
\begin{tabular}{lrr}
\toprule
\multicolumn{3}{l}{\textit{marginal, language-clustered bootstrap}} \\
model & OPR@1bit [95\% CI] & $\eta$ [95\% CI] \\
\midrule
gpt-5.5 & 9.9\% [7.7, 12.3] & 0.641 [0.587, 0.692] \\
gpt-5.6-terra & 6.3\% [4.6, 8.1] & 0.590 [0.543, 0.633] \\
gpt-5.6-luna & 6.3\% [4.6, 8.2] & 0.578 [0.529, 0.625] \\
tencent/hy3 & 3.7\% [1.5, 6.2] & 0.462 [0.420, 0.503] \\
\midrule
\multicolumn{3}{l}{\textit{paired on shared episodes}} \\
contrast & $\Delta$OPR@1bit [95\% CI], $p$ & $\Delta\eta$ [95\% CI], $p$ \\
\midrule
gpt-5.5 vs.\ terra & +3.6\,pp [+1.2, +6.1], 0.006 & +0.051 [+0.037, +0.066], 0.0001 \\
terra vs.\ luna & $0.000$ [$-$2.22, +2.19], 1.0 & +0.011 [$-$0.000, +0.023], 0.064 \\
\bottomrule
\end{tabular}
\end{center}
\end{table}

Table~\ref{tab:epsilon} reports the share of episodes below each candidate
threshold and Table~\ref{tab:stability} the interval width of each measure.
Two points go beyond Section~\ref{sec:opr}.

\textbf{The threshold is frozen.} $\varepsilon$, the cell mix and the seed count
were fixed before the first reported run. A threshold re-chosen after seeing the
numbers is not comparable across years, and comparability across years is the
only reason to fix a definition at all. $\varepsilon = 2$ separates arms more
widely than $\varepsilon = 1$, which is precisely why it was not chosen after the
fact.

\textbf{The two measures resolve differently.} OPR is a binomial over episodes
and discards the magnitude of every error, while $\eta$ pools the decisions those
episodes contain and keeps it. On the frozen mix two arms tie at $6.3\%$,
$58/\NEPSARM{}$ episodes each, while $\eta$ separates them at $0.590$ and
$0.578$. \citet{heineman2025} reach the same conclusion generally, recommending
continuous metrics over binary ones where models must be differentiated, and
\citet{kotawala2026} find a substantial share of public leaderboard pairs
statistically unresolved. Resolving a $2$\,pp gap in OPR at $80\%$ power would
need several thousand episodes per arm.
\begin{figure}[t]
\begin{center}
\includegraphics[width=0.90\linewidth]{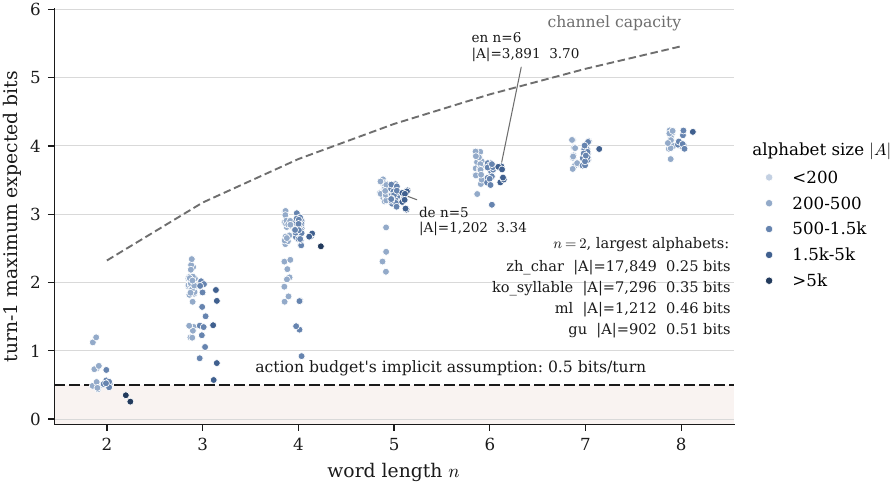}
\end{center}
\caption{\textbf{The feedback channel binds at short word lengths.} At word
length $n$ the environment can return only $\tfrac{(n+1)(n+2)}{2} - 1$ distinct replies (five at $n=2$), so a
cell with a large alphabet cannot be narrowed quickly even with optimal play. Each point is one of the
\NCELLS{} playable cells at its turn-1 information ceiling, the maximum
expected bits over the full action set, jittered within its word length and
shaded by alphabet size. The dashed curve is channel capacity, and the rule at 0.5 bits per turn is the rate the action budget implicitly assumes. Seven cells
fall below it, every one at $n = 2$, including \texttt{zh\_char} ($|A| =
17{,}849$, ceiling 0.25 bits). Because the achievable rate falls further as
the candidate set shrinks, the entropy-optimal policy fails 27 of \NEPSARM{}
episodes, which is why the solve-rate ceiling on this benchmark is 97.0\%, not
100\%.}
\label{fig:ceiling}
\end{figure}

\section{Harness, serving and reproducibility}
\label{app:harness}
\textbf{Action budget.} $2\lceil\log_2|A|\rceil$, clamped to $[12,40]$. A flat
cap is unfair across cells: English at $|A| = 3{,}238$ carries 11.7 bits and
Lithuanian at $|A| = 257$ carries 8.0, and one budget makes the larger cell look
harder when it is only budget-starved. A generous budget wastes only compute,
because each extra action accrues its own regret.

\textbf{Turn protocol.} The model returns one word per turn, which is normalised
under the language's orthography and assigned to one of the four states of
Section~\ref{sec:decomposition}. Rejected actions consume a turn and return no
information.

\textbf{Determinism.} Secrets are drawn by keyed digest of (cell, seed), so any
episode is reproducible from the lock file alone without storing the secret.

\textbf{Serving.} Hosted arms run through a single provider-agnostic client with
jittered exponential backoff, since synchronised retries across a concurrent
sweep produce correlated failures. One arm is self-hosted.

The output-token limit is not independent of the context window, and this is the
interaction that cost \SMALLMODEL{} 34 episodes. A request carries only the
system prompt and the re-rendered position, which grows by about ten tokens per
turn, so the prompt cannot outgrow the window on its own. A turn that exhausts
the generation cap, however, returns no parsable guess, and the harness records
the raw output as the action, so one truncated turn carries its entire output
into the next prompt. Lowering the cap does not fix it, because the server
reserves the generation budget when it admits the request and rejects on
\texttt{prompt + max\_tokens} instead of on the prompt alone. The fix is to bound
the recorded action.

Model identifiers, exact serving parameters, per-arm token limits and software
versions ship with the released environment instead of being printed here.
\section{What the sweeps cost}
\label{app:cost}

Table~\ref{tab:cost} reports what the reported arms cost to run.

\begin{table}[h]
\caption{\textbf{Inference spend, in USD.} Both arms of each model, over the
frozen mix. Figures are provider-billed, except Kimi-K2.6 and
tencent/hy3, which are apportioned from invoices covering more than one model.}
\label{tab:cost}
\begin{center}
\small
\begin{tabular}{llr}
\toprule
model & access & USD \\
\midrule
gpt-5.5 & hosted API & 804 \\
gpt-5.6-terra & hosted API & 147 \\
gpt-5.6-luna & hosted API & 27 \\
deepseek-v4-flash & hosted API & 45 \\
tencent/hy3 & hosted API & $\approx$40 \\
Kimi-K2.6 & hosted API & $\approx$90 \\
\SMALLMODEL{} & self-hosted & 0 \\
Qwen3.8-27B & self-hosted & 0 \\
\midrule
\multicolumn{2}{l}{reported arms} & $\approx$1{,}153 \\
\multicolumn{2}{l}{whole project, including abandoned runs} & $\approx$4{,}000 \\
\bottomrule
\end{tabular}
\end{center}
\end{table}

\section{The reward, and what it costs to compute}
\label{app:rl}
\textbf{The per-step reward.} $r_t = \mathbb{E}[\mathrm{bits}(g_t)] / \max_g
\mathbb{E}[\mathrm{bits}(g)]$, both expectations over the live candidate set, or
the difference form for a regret-shaped signal. Invalid actions need no special
case: numerator $0$, denominator the greedy optimum, so the action is charged
exactly the information it wasted.

\textbf{Normalise by the greedy optimum, not by the anchor.} It is what puts
the reward in $[0,1]$ with a ceiling of exactly $1$ and makes rewards comparable
across cells whose $|A|$ spans two orders of magnitude. Raw expected bits would
be free to compute and would lose both properties. Random-consistent remains an evaluation anchor, and its role in training, if any, is as an action-independent
variance-reduction baseline.

\textbf{Cost of computing the reward.} Scoring the chosen action is
$O(|C|)$ and takes tens of microseconds at every cell size we ship. The
normaliser is $O(|A| \times |C|)$: 143\,ms at $|A| = 3{,}891$ on turn 1. A
random-consistent baseline is $O(|C|^2)$, \emph{cheaper} than the normaliser after turn 1, and the intuition that the baseline is the
expensive part is inverted.

Two properties make the normaliser cheaper in practice than that suggests. The
turn-1 optimum is identical for every episode in a cell, since the candidate set
is all of $A$ before any feedback, so it is computed once and cached. And the
candidate set collapses: on English $n = 6$ the normaliser costs 143\,ms, then
11\,ms, then 0.9\,ms on successive turns. The released implementation is
vectorised and agrees with the naive formulation to $4\times10^{-16}$.
\section{Reference policies and verification}
\label{app:anchors}
\textbf{Random-consistent} is given the answer set $A$, which no model sees. At every
turn it computes, exactly and by enumeration, the words of $A$ consistent with
every reply so far, and guesses one of them uniformly at random. Its knowledge of
the vocabulary and its consistency check are therefore perfect. The only thing it
does not do is choose among the consistent words.
\textbf{Entropy-optimal} evaluates the expected information of every legal action
against the live candidate set and plays the maximiser. Both are scored by the
same code path as a model arm, on the same cells, seeds and secrets.

\textbf{Comparison at the same states.} We replayed every turn and, at the state
the model was in, compared the expected information of its guess with that of a
random guess from the words still consistent with the feedback. For \BESTMODEL{},
rejected guesses account for $43\%$ of the information lost, legal guesses that
contradict earlier feedback for $28\%$, and consistent guesses for $29\%$. On
consistent guesses all \NARMS{} arms beat random choice, by $0.02$ to $0.05$ of the
greedy optimum, with every 95\% interval excluding zero. This holds in every script
family except Japanese, where the two are equal. Inconsistent guesses carry less
information than a random consistent guess (\BESTMODEL{}: $0.68$ against $0.83$).

\textbf{Verification.} Five checks run over the frozen mix. The entropy-optimal
policy returns $\eta = \OPTETA{}$ and OPR@0 $= 100\%$ exactly, which is the
arithmetic identity of Section~\ref{sec:decision-not-outcome} and fails loudly if
numerator and denominator ever diverge. Runtime and offline optimal-bits agree to
$0.0$ across 298 turns. Realised bits over a solved episode sum to $\log_2|A|$
within $10^{-15}$. Regret is never negative. And the secret is never filtered out of its own candidate set, the check that catches an inverted
feedback comparison, which would otherwise show up only as an unexplained solve-rate
loss.
\end{document}